\documentclass{article}

\PassOptionsToPackage{numbers,compress}{natbib}
\usepackage[position, final]{neurips_2026}
\usepackage{graphicx}
\usepackage{wrapfig}
\usepackage{xcolor}

\usepackage{hyperref}
\usepackage{xurl}

\definecolor{bg}{HTML}{F5F5F5}

\definecolor{border}{HTML}{DDDDDD}

\usepackage[utf8]{inputenc} 
\usepackage[T1]{fontenc}    
\usepackage{hyperref}       
\usepackage{url}            
\usepackage{booktabs}       
\usepackage{amsfonts}       
\usepackage{nicefrac}       
\usepackage{microtype}      
\usepackage{xcolor}         
\usepackage{wrapfig}
\usepackage{multirow}

\usepackage{hyperref}
\hypersetup{
    colorlinks=true,
    linkcolor=blue,
    filecolor=magenta,      
    urlcolor=cyan,
    pdftitle={Overleaf Example},
    pdfpagemode=FullScreen,
}

\usepackage{enumitem}
\usepackage{tikz}
\usetikzlibrary{shapes.geometric, arrows.meta, positioning, calc, fit, backgrounds}
\usepackage{booktabs}    
\usepackage{subcaption}  
\usepackage{tabularx}
\usepackage[most]{tcolorbox}
\newtcblisting{promptcode}{listing only, colback=bg, colframe=bg, boxrule=0pt, arc=0pt,
  left=6pt, right=6pt, top=4pt, bottom=4pt,
  listing options={basicstyle=\small\ttfamily, breaklines=true, columns=fullflexible,
    keepspaces=true, showstringspaces=false}}
\definecolor{casestudyblue}{HTML}{2F6DB3}

\newtcolorbox{casestudybox}[1]{
  colback=casestudyblue!2,   
  colframe=casestudyblue!60,
  boxrule=0.5pt,
  arc=2pt,
  left=6pt,
  right=6pt,
  top=5pt,
  bottom=5pt,
  title=\textbf{#1},
  fonttitle=\small,
  coltitle=black
}

\newtcolorbox{remedybox}[1][]{
  colback=blue!5!white,
  colframe=blue!50!black,
  fonttitle=\bfseries,
  title=Remedy#1
}

\title{ From Claims to Context: Holistic Information Verification Requires Contextual Signals}

\author{%
  Emma Kondrup \\ 
  McGill University \\
  Mila - Quebec AI Institue \\
  \texttt{emma.kondrup@mila.quebec} \\
  \And
  Islam Eldifrawi \\
  Université de Sherbrooke \\
  Mila - Quebec AI Institute \\
  \texttt{islam.eldifrawi@usherbrooke.ca} \\
  \And
  Tong Wu \\
  McGill University \\ 
  Mila - Quebec AI Institute \\
   \And
  Zachary Yang \\
  Mila - Quebec AI Institute \\
  \And
  Sebastian Sabry \\
  McGill University \\ 
  Mila - Quebec AI Institute \\
  \And
  Michael Bronstein \\
  University of Oxford \\ 
  AITHYRA \\
  \And
  Jean-François Godbout \\
  Université de Montréal \\ 
  Mila - Quebec AI Institute \\
  \And
  Reihaneh Rabbany \\
  McGill University \\
  Mila - Quebec AI Institute \\
  \And
  Shenyang Huang \\
  University of Oxford\\
}

\begin{document}

\maketitle


\begin{abstract}

Generative AI has dramatically lowered the cost of producing content that is internally coherent and semantically plausible, 
eroding the discriminative signals on which automated fact-checking has historically relied. We argue that the field's claim-centric default is increasingly mis-calibrated for modern online environments. 
The context surrounding a claim and its retrieved evidence which includes their temporal grounding, source attribution, and position within web networks, carries information that content alone does not.
Therefore, automated systems should consider both the claim itself and contextual signals during information verification.
We develop this position along four arguments: first, that (1) machine learning methods should consider the inherent temporal nature of information verification, a process limited by available evidence at the moment of verification. We then argue that contextual signals are useful, (2) broadly, for information verification; 
(3) particularly, in cases where retrieved evidence supports conflicting judgments of the claim; and (4) for detecting varying degrees of verifiability, ambiguity, and subjectivity in a claim.  
We find the latter 
manifests in considerable proportions in a range of popular benchmarks, and outline considerations for designing and evaluating holistic information verification systems based on these insights.

\end{abstract}

\section{Introduction}

Public discourse increasingly unfolds in online environments \cite{benkler_wealth_2007} that span platforms and borders, operate at scale and rapid pace, and exhibit structural complexity. These environments are shaped by evolving technological infrastructures and platform \cite{benkler_wealth_2007, danah_boyd_social_2010} or algorithm~\cite{andrew_guess_how_2023, andrew_guess_reshares_2023} design; and information propagation online is further complexified by its social facets \cite{berinsky2023political} and interfering psychological processes and cognitive biases \cite{pennycook2021psychology, tversky1974}.
Web outlets and social media environments 
have also been shifting away from centralized moderation models \cite{borenstein2025community}, and form increasingly hostile information ecosystems \cite{Dunn2023GenderPlatformGovernance}. 
These dynamics raise concerns for democratic processes \cite{HackenburgInPressLevers, summerfield2024ai, kulveit2025gradual}, as they create systematic opportunities for misinformation dissemination, at risk of shaping individual beliefs and political behaviors \cite{summerfield2024ai}. While the literature remains mixed on the extent of social media's and early AI's impacts in this domain \cite{simon2025dontpanic}, 
generative AI 
models have now attained human-like \cite{DBLP:conf/iclr/ChenS24}, personalizable \cite{Matz2024PersonalizedPersuasion}, persuasive \cite{HackenburgInPressLevers, Matz2024PersonalizedPersuasion} and longitudinal capabilities (both in text form \cite{Costello2024AIConspiracy, Doshi2024SleeperBots, lin2025persuading} and across modalities \cite{chrysidis2026synthetic}). This enables the mass production of highly realistic content that can blur traditional signals of authenticity and further weaken the quality of information online \cite{unesco2025crisis, jaidka2025misinformation, costello2026large}.
In this light, users are faced with the task of navigating increasingly complex and misleading environments when searching for reliable sources \cite{unesco2025crisis}.

\begin{figure}[t]
    \centering
    \includegraphics[width=0.9\textwidth]{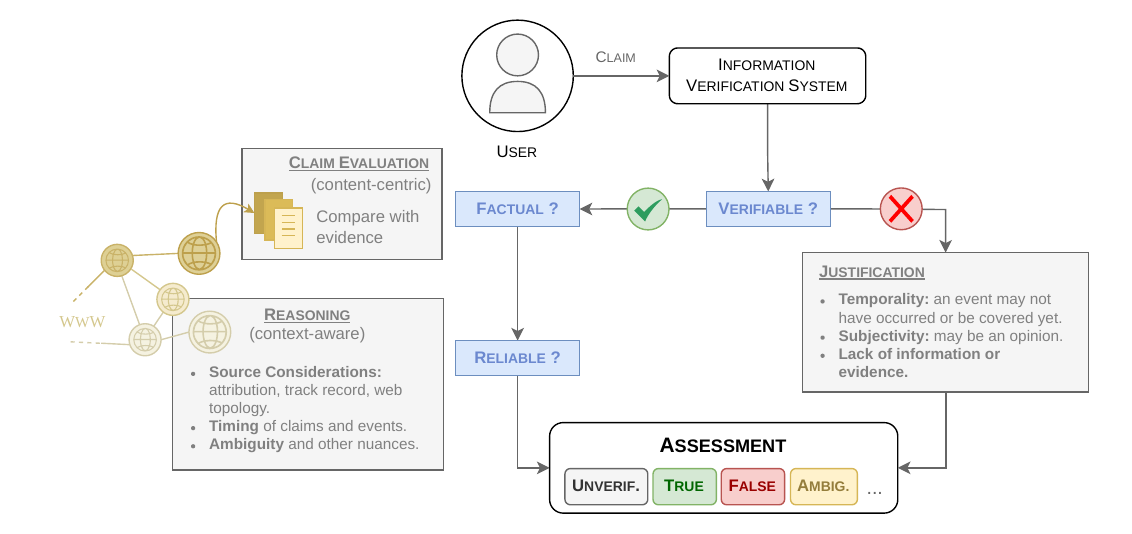}
    \caption{A holistic verification pipeline (proposed) augments content-centric reasoning with context-aware reasoning over source attribution, track record, and temporality. Complementary streams can lead to more nuanced outcomes than a simple binary score.} 
    \label{fig:crown}
\end{figure}

Fortunately, many research efforts have been led, and tools developed, to make this task easier. These often involve 
\textit{information verification;} the broader process of verifying, given some criteria, a piece of information, both in terms of its presented factuality and inferred trustworthiness. 
Assessing each of these points is made harder by the existence of nuanced claims, varying in degrees of verifiability, ambiguity and subjectivity. 
In automated systems, information verification is most often operationalized at the level of individual claims, focusing primarily on their alignment with provided evidence. However, verification in practice extends beyond claim factuality. Surrounding circumstances, background information and relational factors all play central roles in determining the reliability of evidence. \textbf{In this position paper, we argue that, rather than focusing on individual claims' factuality, verification systems should incorporate data-driven contextual information around the claim and retrieved evidence}. These contextual signals include: 
\begin{enumerate}[leftmargin=*]
    \item \textbf{Source Attribution:} Who said the claim and in what context? Who published supporting or refuting evidence? Are the sources primary or secondary? Could they have a conflict of interest? What are their type?
    \item \textbf{Evolving Topological Context:} How the original source of the claim and its supporting evidence have historically evolved, and whether any of them may have been or gotten compromised. Who they cite, and who cites to them, at what frequency?
    \item \textbf{Temporality:} When was the claim made and when was it verified? When were retrieved evidences published?
\end{enumerate}

Current approaches, however, largely ignore these features and center endogenous signals, following supervised~\cite{castillo_information_2011, zhang_fakedetector_2019, kumari_amfb_2021, choudhary_linguistic_2021, kaliyar_fakebert_2021, ruchansky_csi_2017}, semi-supervised~\cite{gupta_tweetcred_2014, paka_cross-sean_2021} and unsupervised paradigms~\cite{xia_information_2012}. This leaves contextual information underutilized and hinders real-world applicability, where evidence is often incomplete, conflicting, or evolving. While factuality remains a necessary component of information verification, 
we argue for a shift from claim-centric verification that relies on endogenous signals, toward holistic frameworks that integrate contextual, structural and temporal signal streams in principled workflows. 
Drawing on expert journalistic practices, we propose such a framework in Figure~\ref{fig:crown}. Professional fact-checkers usually decompose assessments into measurable components, some of which assess past behavior, others transparency and sourcing, for example \cite{mbfc_methodology_2025}.  We also base our arguments on empirical results demonstrating the benefit of using contextual signals in information verification, as well as the assessed prevalence of nuanced claims in popular fact-checking benchmarks, supplemented with a human annotation experiment. Founded on these insights, we lay out recommendations for 
 systems 
 to move towards frameworks with more robust, layered defenses. 

\textbf{Reproducibility:} The data and code pipeline used in our experiments can be found at \url{https://github.com/ekmpa/context}. Detailed methodology is described in Appendix~\ref{app:pipeline}.

\begin{table}[t]
\centering
\small
\caption{Definitions of frequently used terms.}
\label{tab:definitions}
\begin{tabularx}{\textwidth}{@{} l X @{}}
\toprule
\textbf{Term} & \textbf{Definition} \\
\midrule
Context & The surrounding circumstances, background information, and relational factors that determine how a piece of information should be  assessed. It's what transforms raw claims into meaningful, verifiable statements~\cite{srba2026survey}. \\




\midrule
\addlinespace
Factuality & The degree to which generated content matches verifiable real-world facts or can be supported by evidence.``Factuality assesses the extent to which a language utterance relates to real-world information; it is a measure that determines whether utterances correspond to facts, possibilities, or imaginary situations”~\cite{goldin-etal-2025-annotation}. \\
\midrule
\addlinespace
Reliability & The consistency or dependability of information, sources, or a system's behavior over time. For example,  the same answers are obtained when someone else repeats an investigation following the same procedure~\cite{tan-etal-2021-reliability}.\\
\midrule
\addlinespace
Credibility & The extent to which users perceive an information source as trustworthy and expert. Trustworthiness reflects the belief in the source's objectivity and honesty, while expertise pertains to the perceived knowledge and skills necessary to provide accurate information~\cite{LIEW2021101721}. \\
\midrule
\addlinespace

Bias & The use of language that departs from neutrality by conveying a stance, framing, presupposition, or level of certainty that favors one perspective or treats controversial claims as more settled than they are. In simpler words, bias is wording that nudges the reader toward a viewpoint, judgment, or claim instead of presenting the information neutrally~\cite{recasens2013linguistic}.\\




\bottomrule
\end{tabularx}
\end{table}

\section{Automated v. Human Information Verification} 

\begin{figure}
    \centering
    \includegraphics[width=0.85\linewidth]{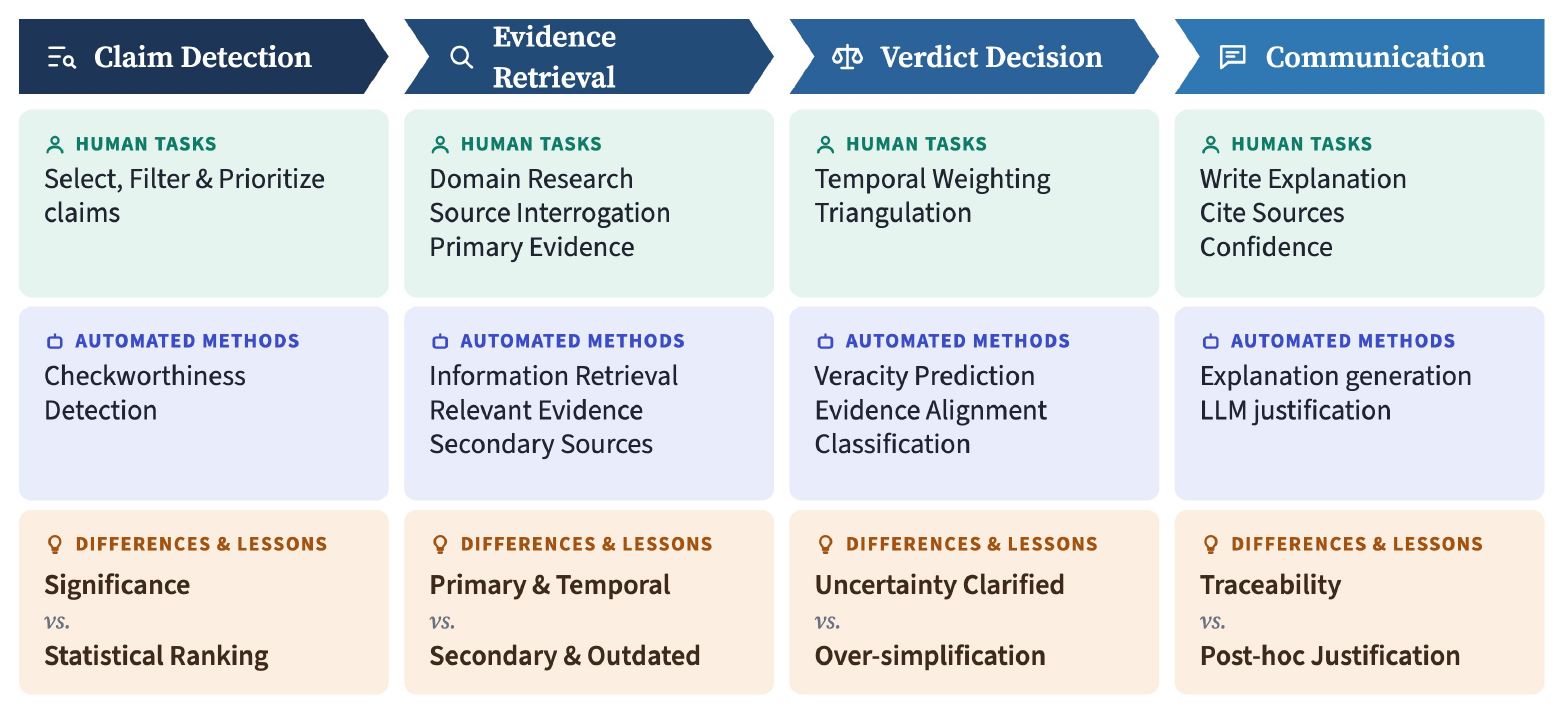}
    \caption{ Comparison of expert fact-checker workflows (top) with automated systems (middle), highlighting four lessons (bottom) where current automated approaches systematically differ from expert practice.} \label{fig:expert}

\end{figure}

We start by providing an overview of the professional fact-checkers workflow, contrasting their approach to current automated fact-checking systems as shown in Figure \ref{fig:expert}. We then identify lessons from professional fact-checkers that can help improve automated fact verification.

\subsection{Automated Information Verification}



\textbf{Claim check-worthiness Detection.} Misinformation detection mainly focuses on verifying the factuality of individual claims. 
First, the check-worthiness of a claim is evaluated. Personal opinions or preferences are filtered out, and the chosen claims must be unambiguous, and verifiable \cite{majer2024claim}.

\textbf{Claim Decomposition and Information Retrieval.} Systems usually decompose longer, complex queries into smaller, atomic claims. They then retrieve relevant evidence using search engines that prioritize ranked sources (mostly secondary sources) and evaluate the veracity of each ~\cite{min_factscore_2023, yang2025realfactbench}.

\textbf{Veracity Prediction.} The overall claim veracity is determined by aggregating the veracity of the individual atomic claims. Automated fact-checking (AFC) systems can produce a range of fine-grained verdicts, depending on the specific target or application.

\textbf{LLM Justification.} Lastly, modern systems relies on LLMs to generate explanations for their final veracity verdict. 
Furthermore, some work adopts augmented and agentic retrieval \cite{tian_web_2024}, combining LLM reasoning with external evidence from knowledge bases or the web \cite{yue_evidence-driven_2024, singhal_evidence-backed_2024, nezafat_fake_2024, braun_defame_2024}. These systems introduce improvements through in-context learning \cite{singhal_evidence-backed_2024}, and multimodal evidence\cite{braun_defame_2024}.

\subsection{Workflow of Human Fact-Checkers}


\textbf{Claim Selection.} Fact-checkers start by selecting claims from trending social media, reader tips, or editorial meetings, then prioritize which ones are check-worthy and urgent. Fact-checkers tend to favor claims that have clear public relevance, strong potential harm, or broad reach, such as statements that could influence elections, public health, or major policy debates \cite{10.1162/tacl_a_00454}.



\textbf{Evidence Collection and Evaluation.}
When an event occurs, fact-checkers prioritize gathering primary evidence by consulting official websites rather than relying on external outlets. They do not just collect sources; they interrogate them for relevance, credibility, and time frame, and compare them against one another \cite{warren2025show}. A widely-used practice is to \textit{triangulate} multiple credible sources, and to remain  
explicit about what is known versus uncertain~\cite{newsguard}, to ultimately reach a verdict. 
 
\textbf{Writing the Final Explanation.} Fact-checkers prefer producing explanations that are replicable, so readers can independently verify claims. 
They present complexity clearly and report confidence, particularly
when evidence is mixed or incomplete \cite{MBFC_edit_prc}.

\subsection{Lessons from Expert Fact-Checkers}


\textbf{Claim Check-worthiness.} Professional fact-checkers select claims based on editorial judgment, and public interest. Automated systems select claims based on statistical ranking or classification from labeled data \cite{graves2018understanding}. In practice, humans decide check-worthiness by asking, ``Is this important enough and meaningful enough to check?'', while AFC systems ask, ``Does this look like a claim that resembles previously labeled check-worthy examples?''. 

\textbf{Primary Evidence Sources}. When evidence is drawn directly from the original source rather than from news outlets or other secondary sources, it reduces the risk of bias or misinterpretation introduced through intermediary reporting, leading to a more accurate evaluation \cite{warren2025show}.

\textbf{Temporality in Evidence Retrieval.} Professional fact-checkers rely on the most up-to-date evidence. Castelo et al.~\cite{sonia_castelo_topic-agnostic_2019} showed that evidence evolves over time. Most widely used benchmarks are static~\cite{tian_web_2024, carragher_detection_nodate}, and may rapidly become obsolete \cite{carragher_detection_nodate}. Recent efforts begin to address this by incorporating temporal signals, for instance, through temporal web graphs \cite{yang_domaindemo_2025, kondrup_credibench_2025, noauthor_common_2010}.

\textbf{Addressing Uncertainty.} When faced with uncertainty, professional fact-checkers acknowledge the limitations in their process. Automated systems that rely on web retrieval might gather conflicting evidence especially for ongoing events, where news outlets may have different narratives. Recent approaches try to address this through techniques such as source credibility-aware fact-checking \cite{cui_deterrent_2020}, or credibility-aware attention \cite{deng_cram_2025}.

\textbf{Traceability and post-hoc justifications.} Human fact-checkers document their process in detail. This makes their decisions auditable, because another fact-checker can inspect and follow the same process. LLM fact-checkers can generate fluent explanations, but these are often rationalizations rather than faithful records of internal reasoning. A model may give a convincing justification even when the underlying decision came from a latent classification step, not from a human-like evidentiary process. This implies that the explanation can be useful for presentation, but weaker as evidence of how the answer was actually produced~\cite{warren2025show}.





\section{Contextual Signals Are Crucial for Information Verification} \label{sec:advantage}


We argue that contextual signals enable holistic verification in four distinct ways.
\emph{Temporality}~(Section~\ref{sec:temporal}) governs what evidence or information exists at verification time; \emph{source context}, both source attribution and topological context, forms a useful signal complementary to claim factuality (Section~\ref{sub:source}); 
\emph{conflict resolution}~(Section~\ref{sub:conflict}) arbitrates when evidences disagree; and \textit{verifiability}~(Section~\ref{sub:verify}) determines whether a claim admits a determinate verdict at all. These arguments are supported by literature, expert practices and empirical results on six widely-used benchmarks.

\subsection{Information Verification is Constrained by its Temporal Context}\label{sec:temporal}


Claim verification is inherently dynamic and constrained by available evidence. 
The world knowledge used by any verification system is itself dynamic: the state of the world is constantly evolving, with emerging facts and relations~\cite{gastinger2024tgb,ding2024temporal,li2021temporal}. Therefore, the truthfulness of a claim, the set of evidences used to assess it and the reliability of such evidences are all subject to the time of verification~\cite{allein2021time,allein2023implicit}. We argue that information verification entails four main temporal axes, each introducing distinct failure modes that can be overlooked by content-centric systems and static benchmarks:

\begin{enumerate}[leftmargin=*]
    \item \textbf{Reference time of the claim}: the moment to which the claim's truth value is anchored. \emph{Failure mode}: aligning the evidence to the wrong period, producing a confident verdict about a different proposition than the one being asked. \citet{allein2021time} operationalize claim publication date as a ranking signal, and~\citet{allein2023implicit} extend this to in-text time expressions.

    \item \textbf{Retrieval time}: the moment of which the evidence is obtained from the web or a knowledge base. \emph{Failure mode:} search rankings can favor relevance (popularity, link structure, click history) over recency, therefore an older more established article can outrank a newer correction. Search indexes themselves are also periodic web snapshots; so even at query time, the verifier is reading a version of the web that lags behind reality. 

    \item \textbf{Publication time of evidence}: the moment at which an evidence was authored. \emph{Failure mode:} uniformly weighting outdated and recent information can lead to order-dependent and potentially misleading conclusions.

    \item \textbf{Knowledge cutoff of LLM}: the cutoff date of an LLM's training corpus. \emph{Failure mode}: when asked questions about events past the cutoff time, LLMs routinely hallucinate or return outdated responses. \citet{dhingra2022templama} explicitly distinguishes when a fact is true from when the LM was trained on it, and post-cutoff drops have since been quantified empirically~\citep{braun_defame_2024}.

\end{enumerate}

Conflating these axes can obscure a verification system failing along any one of them while appearing competent. 
The case study in Appendix \ref{app:casestudy-attention} shows a real-world example of such failure mode. 


\textbf{RAG does not resolve temporality.} While RAG helps models use up-to-date information, it 
only surfaces evidence without ensuring the model uses it correctly. Up-to-date search augmentation has shown to be insufficient on fast-changing or false-premise queries \cite{vu2024freshllms}, 
and frontier reasoning models struggle with claims that require reasoning over specific time ranges~\citep{strong2025tsver}. This failure mode parallels long-standing concerns about cherry-picking time windows in statistical journalism~\citep{asudeh2020cherry}.
Professional fact-checkers, in contrast, weigh multiple selection factors when deciding which claims merit verification at
all~\citep{cazzamatta2025truthgame}, treating temporal context as
inseparable from the verification task itself.

\begin{tcolorbox}[
  colback=blue!5,
  colframe=white,
  boxrule=0pt,
  left=5pt, right=5pt, top=3pt, bottom=3pt,
]
\textbf{\textit{Remedy:} Build Living Fact-Checking Benchmarks.}

Benchmarks should reflect the evolving nature of the
world. LLM evaluation already uses \textbf{timestamped, regularly
updated benchmarks} (e.g., LiveBench~\citep{livecodebench}'s monthly updates).
Fact-checking is moving in the same direction, with emerging web-scale temporal
datasets~\citep{yang_domaindemo_2025,kondrup_credibench_2025}. Since verdicts
themselves evolve~\citep{huang2026deepfact}, labels should be treated as
revisable~\citep{kommers2026computational}. Versioned benchmarks can preserve
reproducibility; ideally, claims and evidence should all be archived, timestamped and
regularly updated.
\end{tcolorbox}


\subsection{Source Context Provides Signals Complementary to Claim Factuality} 
\label{sub:source}

Below, we argue that automated assessments should include comprehensive evidence source attribution and assessments, based on existing literature and empirical evidence.

\begin{table}[t]
\centering
\caption{Accuracy across fact-checking benchmarks comparing baseline RAG against different augmentations: Structural Information around retrieved evidence sources (Topology 1-Hop and 2-Hop, providing domain names of each source's neighbors across 3 months) and Source Attribution (prompt engineering for context reasoning or numerical source scores). \textbf{First} and \emph{second} best performances per dataset are highlighted.}
\vskip .1in
\label{tab:results}
\resizebox{\textwidth}{!}{%
\begin{tabular}{lccccc}
\toprule
Dataset & RAG & + Topology (1-Hop) & + Topology (2-Hop) & + Reasoning & + Reliability Score \\
\midrule
RUMORS \cite{RUMORS} & 0.70 {\scriptsize$\pm$0.02} & \textbf{0.75 {\scriptsize$\pm$0.01}} & \emph{0.72 {\scriptsize$\pm$0.01}} & 0.70 {\scriptsize$\pm$0.04} & 0.70 {\scriptsize$\pm$0.02} \\
LIAR \cite{wang_liar_2017} & 0.49 {\scriptsize$\pm$0.02} & 0.50 {\scriptsize$\pm$0.01} & 0.50 {\scriptsize$\pm$0.01} & 0.49 {\scriptsize$\pm$0.01} & \textbf{0.58 {\scriptsize$\pm$0.01}} \\
ISOT \cite{isot} & 0.49 {\scriptsize$\pm$0.02} & 0.52 {\scriptsize$\pm$0.02} & \emph{0.53 {\scriptsize$\pm$0.01}} & 0.50 {\scriptsize$\pm$0.01} & \textbf{0.54 {\scriptsize$\pm$0.02}} \\
ClaimsKG \cite{tchechmedjiev_claimskg_2019} & 0.46 {\scriptsize$\pm$0.01} & 0.46 {\scriptsize$\pm$0.01} & 0.46 {\scriptsize$\pm$0.02} & \emph{0.47 {\scriptsize$\pm$0.01}} & \textbf{0.48 {\scriptsize$\pm$0.01}} \\
FakeCovid \cite{DBLP:journals/corr/abs-2006-11343} & 0.46 {\scriptsize$\pm$0.03} & \textbf{0.57 {\scriptsize$\pm$0.05}} & \emph{0.53 {\scriptsize$\pm$0.05}} & 0.47 {\scriptsize$\pm$0.02} & 0.50 {\scriptsize$\pm$0.05} \\
Benjamin \cite{DBLP:journals/corr/HorneA17} & 0.63 {\scriptsize$\pm$0.03} & \textbf{0.68 {\scriptsize$\pm$0.04}} & \emph{0.67 {\scriptsize$\pm$0.02}} & 0.63 {\scriptsize$\pm$0.04} & 0.62 {\scriptsize$\pm$0.04} \\
\bottomrule
\end{tabular}
}
\end{table}

\paragraph{Experimental Set-Up.} 

 We measure the benefit of augmenting a RAG-based fact-checking system with source attribution reasoning, reliability scores, as well as evolving structural context. We use the RARR~\cite{gao-etal-2023-rarr} and FactTool fact-checking pipeline implementations from OpenFactCheck~\cite{wang2025openfactcheck}, and evaluate them on 6 widely-used fact-checking datasets (as seen in Table \ref{tab:results} or Appendix \ref{app:data}). For source attribution reasoning, retrieval prompts include the domain name of each evidence source, and direct the model to reason about it and its motives (prompts in Appendix \ref{app:pipeline}). For  reliability scores, we provide the domain name as well as the source's numerical reliability score, as aggregated from fact-checking organizations by Lin et al. \cite{lin_high_2023}. Finally, for the evolving structural context, we use the sources' 1- and 2-Hop neighborhoods over the 3 latest months of the CrediBench Webgraphs \cite{kondrup_credibench_2025}. We evaluate these augmentations on two LLMs, one proprietary (GPT-5 Mini \cite{openai_gpt-5_2025}) and one open-weight (Qwen3-1.7B~\cite{qwen3_1_7b}). LLMs are equipped with web search with a common 5 rounds, each with up to 5 documents, per query \cite{curtis_veracity_2025}. Experiments are reported as mean and standard deviation across 5 seeds. Details on the pipeline's implementation, hyperparameters, and prompts used can be found in Appendix \ref{app:pipeline}, and the Qwen and FactTool results in Appendix \ref{app:exps}. 

\color{black}

\paragraph{Web Topology.} 
The reliability of a web source can be expressed through its topological features in webgraphs, where edges represent hyperlinking activity (a website linking to another's page). Modeling sources in this way, topological context captures how information is embedded online and encodes patterns of citation, endorsement, and co-occurrence. Topological features are most often used in their implicit or lower-level form (e.g., 1-hop interactions such as direct links or retweets) and layered onto otherwise content-centric models ~\cite{yang2025realfactbench, fan_yang_xfake_2019, gupta_tweetcred_2014, kazuyoshi_ootani_external_2018}. Broader endorsement signals \cite{brin_anatomy_1998, kleinberg_authoritative_1999, langville_survey_2006}, mesoscopic patterns \cite{del_vicario_echo_2016, shao_spread_2018, pacheco_uncovering_2021, carragher_detection_nodate} and global structure \cite{aggarwal_assessment_2014, katherine_ognyanova_network_2021, hu_compare_2021, bian_rumor_2020, zhao_fake_2024} all also provide rich information, but their integration in automated fact-checking (AFC) systems remains limited, often constrained to small scales, claim- or article-level settings, and scoped on a single or small set of platforms; limiting their real-world applicability. 
This persists even though source topology is now widely recognized as central to misinformation dynamics \cite{carragher_detection_nodate, daron_acemoglu_model_2022}, 
  and 
  is already being actively exploited by malicious actors \cite{carragher_misinformation_2025, zhang_search_2016, sehgal_mutual_2021, williams_search_2023}. Particularly, Search Engine Optimization (SEO) practices can be leveraged to bolster websites in search rankings, leading to higher integration into information ecosystems and scraping pipelines ~\cite{zhang_search_2016}. The adoption of this practice by malicious actors~\cite{sadeghi2025moscow_ai_propaganda, carragher_misinformation_2025, carragher_detection_nodate} further motivates the principled integration of topological awareness in verification systems. In Table \ref{tab:results}, we show the results of the standard and augmented RAG conditions. 
Topological augmentations provide considerable gains on most benchmarks, with some variation across datasets, improving performance by up to $10.72\%$ on GPT-5-Mini (Table~\ref{tab:results}) and 11.1\% on Qwen3-1.7B (Appendix \ref{app:results}) -- illustrating the usefulness of evolving topological source signals for AFC. 1- and 2-Hop performance is comparable, suggesting that the major improvement comes from incorporating structure, and that widening the breadth of the topological information provided may only prove beneficial on certain datasets. 
These improvements suggest that some misinformation domains can be structurally distinctive and integrating structural and temporal signals shows a clear benefit when performing fact-checking.

\begin{tcolorbox}[
  colback=blue!5,
  colframe=white,
  boxrule=0pt,
  left=5pt,
  right=5pt,
  top=3pt,
  bottom=3pt,
]
\textbf{\textit{Remedy:} Use Topology-Aware Methods.}

We argue that verification systems should \textbf{integrate web topology, since hyperlink
structures encode useful contextual signals that are not recoverable from content alone.} 
Combining Graph Neural Networks or Graph Transformers and text embeddings from LLMs to jointly learn structural patterns with the text features~\cite{carragher_misinformation_2025, kondrup_credibench_2025}, forms a promising avenue for topology-aware, multi-modal verification systems. 
\end{tcolorbox}

\paragraph{Source Attribution.}
On a lower level, source quality can already be encoded in simpler, useful ways. Its context's value is recognized by experts \cite{mbfc_methodology_2025} and the literature \cite{kommers2026computational, kondrup_credibench_2025}, 
and has also been shown to be one of the few effective user-facing mitigation strategies against the spread of disinformation \cite{sultan2024, berinsky2023political}. The last two columns of Table \ref{tab:results} show the results of augmenting a standard RAG fact-checking pipeline with the two Source Attribution augmentations (described above and further in Appendix \ref{app:pipeline}). 
Adding source attribution with a numerical reliability score improves performance across benchmarks, except for the Benjamin dataset for the GPT model; other datasets see performance jumps of up to 8.5\%. For Qwen, this augmentation leads to improvements of up to 12.4\%, and improves performance on all datasets except for RUMORS (Appendix \ref{app:results}). The reasoning's effect is more variable; negligible in most datasets using GPT, but leading to strong improvements on Qwen, even up to 12.2\% (FakeCovid).
Overall, the consistent gains demonstrate the importance of evaluating information sources in AFC.


\begin{tcolorbox}[
  colback=blue!5,
  colframe=white,
  boxrule=0pt,
  left=5pt,
  right=5pt,
  top=3pt,
  bottom=3pt,
]
\textbf{\textit{Remedy:} Integrate Source Attribution Modules.}

Misinformation research has measured features pertaining to web sources' reliability, such as domain credibility or bias~\cite{mbfc_methodology_2025}. While generalizing these to the web scale remains an open research challenge, it is still possible and ideal to \textbf{augment AFC systems with diverse source attribution mechanisms}. Prompt engineering for context reasoning and numerical reliability representations, which our empirical results show to be beneficial, form two of the possible avenues for such mechanisms. This should be done for retrieved evidence, as well as the claim itself, as 
fact-checking practices and the literature suggests
~\cite{10.1162/tacl_a_00454}. 
By enhancing the robustness of justifications, this could also help enhance trust in models~\cite{10.1162/tacl_a_00454}.
\end{tcolorbox}

\subsection{Context can Help Determine Which Sources to Trust Under Conflict} 
\label{sub:conflict}

\textbf{Conflicting evidence is common.} In our audit of 6 fact-checking benchmarks, we observe that 4 (RUMORS, ClaimsKG, FakeCovid and Benjamin) have over 10\% of queries with conflicting evidence. In particular, ClaimsKG has the highest ratio, with 19.7\% of conflicting evidence. The RARR pipeline inherently works by aggregating single-evidence-based predictions, making conflict evidence rates directly measurable; detailed statistics are reported in Appendix~\ref{app:conflict}. Despite the prevalence of such instances,
current LLM-RAG pipelines focus on retrieving evidences by content relevance, often ignoring the credibility of the evidences~\cite{wan2024evidence,hong2024gullible}. 
A claim's factuality can lead to differing answers based on its context, 
forming temporal (sources from different periods) or factual (two sources claim logically opposing facts) conflicts. 
Determining which sources are primary and secondary, which can be informed by source context \cite{mbfc_methodology_2025}, can be a first step for resolving such conflicts. While content-level signals are essential for factuality assessment, inferring these traits pertaining to a source's trustworthiness requires broader context. Emerging truth-discovery work has notably shown the performance gains in these settings, from considering source reliability \cite{hwang2025rarag, yin2008truthfinder}. The directional consistency of these results across mechanistically distinct architectures motivates our position: conflict resolution is precisely the regime where content-only signals are insufficient. 
The 2016 ``Pope endorses Trump'' fake-news story further illustrates how contextual signals enable conflict resolution where content alone can fail: Appendix~\ref{app:casestudy-pope} details the case.

\begin{tcolorbox}[
  colback=blue!5,
  colframe=white,
  boxrule=0pt,
  left=5pt,
  right=5pt,
  top=3pt,
  bottom=3pt,
]
\textbf{\textit{Remedy:} Use Context-Aware Conflict Resolution Modules.}

We argue that \textbf{automated methods should treat conflicting evidence in principled ways, and accordingly express conflicting views or uncertainties}. Professional fact-checkers recognize that concurrent narratives can exist \cite{warren2025show}, and integrating conflict resolution and uncertainty quantification modules that leverage context could translate this practice into automated systems.
\end{tcolorbox}




\subsection{Subjectivity on a Spectrum: Nuances are Prevalent in Fact-Checking} \label{sub:verify}

\begin{table}[t] 
\centering
\resizebox{0.8\textwidth}{!}{%
\begin{tabular}{lcccc}
\toprule
Dataset & \% Unverifiable & \% Ambiguous & \% Opinion & Total \\
\midrule
 LIAR \cite{wang_liar_2017} & 0.2 & 77.4 & 3.8 & 3\,000   \\
DeFakts \cite{ashraf-etal-2024-defakts}  & 6.0 & 40.1 & 45.2 & 3\,000 \\
FakeCovid \cite{DBLP:journals/corr/abs-2006-11343} & 6.8 & 0.0 & 2.2  & 236 \\ 
Benjamin Political News \cite{DBLP:journals/corr/HorneA17} & 3.7 & 0.0 & 0.0 & 326 \\ 
RUMORS \cite{RUMORS}  & 1.5 & 14.5 & 1.86 & 1\,021  \\
ClaimsKG \cite{tchechmedjiev_claimskg_2019} & 0.4 & 19.9 & 4.6 & 3\,000 \\ 
ISOT Fake News \cite{isot} & 4.4 & 0.0 & 0.0 & 2\,000 \\ 
\bottomrule
\end{tabular}
}
\vskip .1in
\caption{Benchmarks exhibit high and varied rates of nuanced claims, yet these differences are not explicitly attributed or considered in most evaluations. Here, a `Verifiable' Query has \textit{at least one} justifiable answer, `Ambiguous' Queries may have \textit{multiple concurrent ones}, and `Opinions' are primarily subjective claims, as assessed by GPT-5 mini with web search.} 
\label{tab:data_stats}

\end{table}

As we have now explained, many claims' factuality can be context-dependent, and a verifier that strips their context can erroneously produce a confident verdict on a claim that was never fully specified. 
Source and evidence context enable verification systems to locate a claim along the spectrum of subjectivity before committing to a verdict. On the other hand, disregarding these nuances, as current methods largely do, risk leading to non-trivial misclassification errors. 
Our audit of widely-used fact-checking datasets, in Table \ref{tab:data_stats}, quantifies the substantial rates of different types of nuances in claims with GPT-5 Mini with web search. 
Specifically, we analyze the following types of nuances (prompts used can be found in Appendix \ref{app:pipeline}): 

\textit{\textbf{Unverifiable}} claims that do not have even one single justifiable answer, due to for example temporal uncertainty, because a claim is purely an opinion, or because of incomplete knowledge or evidence~\cite{thorne_fever_2018}. Our audit finds 0.2 to 6.8\% of benchmark queries assessed as unverifiable in this way. 

\textit{\textbf{Ambiguous}} claims, on the contrary, admit multiple co-occurring answers, each justifiable depending on context (e.g., temporal or geographic) \cite{nakov_overview_2021}. The ambiguity stems from the broadness that the lack of context imposes. 
Our audit finds up to 77.4\% of benchmark queries are ambiguous in this sense, even when single answers are expected as the correct label. 

Finally, \textit{\textbf{Opinions}} express a subjective judgment, rather than a verifiable fact \cite{yang2025realfactbench}. Up to 45.2\% of evaluated queries fall in this category. While partially subjective claims can sometimes be verified, this is not always the case, and this nuance should be integrated in benchmarks and models.

Table \ref{tab:data_stats} shows these nuances' prevalence, making the usual True/False framing contestable: ambiguous and subjective claims sometimes form the majority of a dataset, yet these traits are rarely surfaced in dataset attributes or model evaluation. 
Expanding the benchmark audit with a human annotation experiment, we find that even experts struggle to classify these different types of nuances (inter-annotator agreement ranges from 39\% to 45\%), though they generally report similar rates of nuanced claims: results are detailed in Appendix~\ref{app:annotation-study}. This also supports that ignoring these nuances also ignores a real source of evaluation noise across current benchmarks. 

\begin{tcolorbox}[
  colback=blue!5,
  colframe=white,
  boxrule=0pt,
  left=5pt,
  right=5pt,
  top=3pt,
  bottom=3pt,
]
\textbf{\textit{Remedy:} Set \& Use Comprehensive Benchmarking Standards.}

Considering the prevalence of nuanced claims (above) and of conflicting evidence (Section \ref{sub:conflict}) in fact-checking, new benchmarks could help models towards context-aware verification by \textbf{attributing claims at release time (and if later updated) for verifiability, ambiguity, and subjectivity}. This would allow to train models that avoid confidently judging unverifiable claims, and to compare accuracy across claim types. Importantly, all claims and evidence should ideally also be time-stamped.

\end{tcolorbox}

\section{Alternative View: Content-Only Verification is Sufficient and Safer}



The most direct counter to our position holds that verification systems should restrict themselves to the claim and the evidence only, on four grounds. First, content-only verification avoids the \textit{genetic fallacy} \cite{damer1995relevance}: every claim is evaluated on its merits rather than its provenance, whereas context-aware systems risk dismissing true claims from low-reputation sources and accepting false ones from high-reputation sources. In the extreme case, factuality is objective. As such, the context, source of the claim, or surrounding circumstances do not determine the factuality. Second, context signals \textit{increase the attack surface}. Context signals are manipulable: malicious actors increasingly exploit structural features such as backlinks and citation patterns, as illustrated by the Pravda network \cite{sadeghi2025moscow_ai_propaganda} and the SEO manipulation campaigns documented by Williams and Carley \cite{williams_search_2023}. Third, a content-only verdict is \textit{reproducible} from the claim text and a fixed knowledge base, whereas context-aware verdicts depend on the unstable state of the web. Fourth, content-only methods \textit{scale} better. Context-aware verification requires billion-scale temporal webgraphs, source-reliability databases, neighbour lookups, and versioned benchmarks. Not all contextual signals are readily available.


We find these objections substantive. The first two concerns are epistemic. The evidence to support or refute claims can encode different curation choices, source-selection biases, and temporal cutoffs. Generative models mass-produce stylistically authentic content, collapsing the discriminative power of content alone. In real-world settings, claims are often ambiguous and involve conflicting or partial evidence. Therefore, the right response is to combine these contextual signals so that no single channel is decisive. Mirroring the triangulation practices of expert fact-checkers improves understanding and comparison across conflicting pieces of evidence. This also addresses the increased attack surface. While individual signals are manipulable, coordinated manipulation across content, structural, and temporal channels is substantially more expensive than gaming any one of them. 

The remaining objections concern engineering tradeoffs. On reproducibility, the contrast with content-only verification is overstated: knowledge bases also drift, are revised, and embed their own version histories, so the ``fixed knowledge base'' baseline is itself a moving target. The appropriate response is thus explicit versioning, transparent and contestable source-reputation signals, and clear documentation of how scores are derived and revised. Although this incurs higher infrastructure cost, it is increasingly being amortised: webgraph and temporal datasets such as CrediBench and DomainDemo \cite{kondrup_credibench_2025, yang_domaindemo_2025} are emerging as shared public resources. On scale, overhead should be proportional to verification stakes. Low-stakes applications may rely on lighter pipelines, while high-stakes ones (e,g., election-period or public-health) justify the cost of the holistic infrastructure.

\section{Conclusion}

Current ML approaches to information verification often treat claim factuality as a binary classification task against a set of evidence. As generative AI models flood the online environment with more coherent and stylistically authentic text, the content-level signals alone are becoming insufficient for modern information ecosystems. However, the verification process itself is constrained by time, shaped by 
global online ecosystems and complicated by the nature of claims themselves. In this paper, we argue that the right approach is to broaden what verification systems consider in their assessments; and namely, to integrate contextual signals around claims and evidence sources. 

We developed this position along four threads. First, verification is inherently temporal, and we outlined four distinct temporal axes that current workflows and static benchmarks would fail to model. Second, it is important to model claims' and evidence's context, both attributing sources and considering their evolving topological structure, which can provide discriminative signals that content alone cannot. 
Third, when evidence conflicts, contextual signals provide the key basis to resolve such conflict in a principled way, such as by identifying which ones are primary versus secondary evidence. Lastly, claims can be ambiguous, subjective or unverifiable, further suggesting that the usual True or False binary classification framing of the task, oversimplifies real-world nuances. Along each of these threads, we propose remedies of promising future directions to tackle these challenges. We believe that by modeling contextual signals along with the claim content itself, one can build more robust and interpretable automated 
verification systems, suitable for the rapidly-evolving online landscape. We hope this work invites discussion and debate within the field around its claim-centric focus, 
and motivates future work on building living benchmarks, contextual-aware architectures and overall 
holistic information verification systems.

\newpage

\bibliographystyle{plainnat}
\bibliography{refs}

@article{allein2021time,
  title     = {Time-aware evidence ranking for fact-checking},
  author    = {Allein, Liesbeth and Augenstein, Isabelle and Moens, Marie-Francine},
  journal   = {Journal of Web Semantics},
  volume    = {71},
  pages     = {100663},
  year      = {2021},
  publisher = {Elsevier}
}

@misc{bbc2017key,
  author       = {{BBC News}},
  title        = {Busting the attention span myth},
  howpublished = {\url{https://www.bbc.co.uk/news/health-38896790}},
  year         = {2017},
  note         = {Accessed: 2026-05-05}
}

@misc{egan2016attention,
  author       = {Egan, Timothy},
  title        = {The Eight-Second Attention Span},
  howpublished = {\url{https://www.nytimes.com/2016/01/22/opinion/the-eight-second-attention-span.html}},
  month        = jan,
  year         = {2016},
  note         = {The New York Times, Opinion section. Accessed: 2026-05-05}
}

@incollection{damer1995relevance,
  author    = {Damer, T. Edward},
  title     = {The Relevance Criterion},
  booktitle = {Attacking Faulty Reasoning: A Practical Guide to Fallacy-Free Arguments},
  edition   = {3rd},
  chapter   = {2},
  pages     = {12},
  publisher = {Wadsworth Publishing Company},
  address   = {Belmont, CA},
  year      = {1995}
}

@inproceedings{allein2023implicit,
  title     = {Implicit temporal reasoning for evidence-based fact-checking},
  author    = {Allein, Liesbeth and Saelens, Marlon and Cartuyvels, Ruben and Moens, Marie Francine},
  booktitle = {Findings of the Association for Computational Linguistics: EACL 2023},
  pages     = {176--189},
  year      = {2023},
  doi       = {10.18653/v1/2023.findings-eacl.13}
}

@article{gastinger2024tgb,
  title   = {Tgb 2.0: A benchmark for learning on temporal knowledge graphs and heterogeneous graphs},
  author  = {Gastinger, Julia and Huang, Shenyang and Galkin, Mikhail and Loghmani, Erfan and Parviz, Ali and Poursafaei, Farimah and Danovitch, Jacob and Rossi, Emanuele and Koutis, Ioannis and Stuckenschmidt, Heiner and others},
  journal = {Advances in neural information processing systems},
  volume  = {37},
  pages   = {140199--140229},
  year    = {2024}
}

@inproceedings{li2021temporal,
  title     = {Temporal knowledge graph reasoning based on evolutional representation learning},
  author    = {Li, Zixuan and Jin, Xiaolong and Li, Wei and Guan, Saiping and Guo, Jiafeng and Shen, Huawei and Wang, Yuanzhuo and Cheng, Xueqi},
  booktitle = {Proceedings of the 44th international ACM SIGIR conference on research and development in information retrieval},
  pages     = {408--417},
  year      = {2021}
}

@inproceedings{ding2024temporal,
  title     = {Temporal fact reasoning over hyper-relational knowledge graphs},
  author    = {Ding, Zifeng and Wu, Jingcheng and Wu, Jingpei and Xia, Yan and Xiong, Bo and Tresp, Volker},
  booktitle = {Findings of the Association for Computational Linguistics: EMNLP 2024},
  pages     = {355--373},
  year      = {2024}
}

@misc{attention_span_goldfish,
  title        = {You Now Have a Shorter Attention Span Than a Goldfish},
  author       = {{Time}},
  year         = {2015},
  url          = {https://time.com/3858309/attention-spans-goldfish/},
  note         = {Accessed: 2026-05-04},
  howpublished = {\url{https://time.com/3858309/attention-spans-goldfish/}}
}

@inproceedings{livecodebench,
  author    = {Naman Jain and
                  King Han and
                  Alex Gu and
                  Wen{-}Ding Li and
                  Fanjia Yan and
                  Tianjun Zhang and
                  Sida Wang and
                  Armando Solar{-}Lezama and
                  Koushik Sen and
                  Ion Stoica},
  title     = {LiveCodeBench: Holistic and Contamination Free Evaluation of Large
                  Language Models for Code},
  booktitle = {The Thirteenth International Conference on Learning Representations,
                  {ICLR} 2025, Singapore, April 24-28, 2025},
  publisher = {OpenReview.net},
  year      = {2025},
  url       = {https://openreview.net/forum?id=chfJJYC3iL},
  bibsource = {dblp computer science bibliography, https://dblp.org}
}

@inproceedings{majer2024claim,
  title     = {Claim Check-Worthiness Detection: How Well do LLMs Grasp Annotation Guidelines?},
  author    = {Majer, Laura and {\v{S}}najder, Jan},
  booktitle = {Proceedings of the Seventh Fact Extraction and VERification Workshop (FEVER)},
  pages     = {245--263},
  year      = {2024}
}

@misc{mbfc_methodology_2025,
  author       = {{Media Bias Fact Check}},
  title        = {Methodology},
  year         = {2025},
  howpublished = {\url{https://mediabiasfactcheck.com/methodology/}}
}

@misc{newsguard,
  author       = {NewsGuard},
  title        = {NewsGuard Editorial Process},
  url          = {https://www.newsguardtech.com/ratings/rating-process-criteria/},
  note         = {Accessed 2026-05-04},
  year         = {2026},
  howpublished = {\url{https://www.newsguardtech.com/ratings/rating-process-criteria/}}
}

@article{10.1162/tacl_a_00454,
  author   = {Guo, Zhijiang and Schlichtkrull, Michael and Vlachos, Andreas},
  title    = {A Survey on Automated Fact-Checking},
  journal  = {Transactions of the Association for Computational Linguistics},
  volume   = {10},
  pages    = {178-206},
  year     = {2022},
  month    = {02},
  issn     = {2307-387X},
  doi      = {10.1162/tacl_a_00454},
  url      = {https://doi.org/10.1162/tacl_a_00454},
  eprint   = {https://direct.mit.edu/tacl/article-pdf/doi/10.1162/tacl_a_00454/1987018/tacl_a_00454.pdf}
}

@inproceedings{goldin-etal-2025-annotation,
  title     = {An Annotation Scheme for Factuality and Its Application to Parliamentary Proceedings},
  author    = {Goldin, Gili  and
      Wigderson, Shira  and
      Rabinovich, Ella  and
      Wintner, Shuly},
  editor    = {Angelova, Galia  and
      Kunilovskaya, Maria  and
      Escribe, Marie  and
      Mitkov, Ruslan},
  booktitle = {Proceedings of the 15th International Conference on Recent Advances in Natural Language Processing - Natural Language Processing in the Generative AI Era},
  month     = sep,
  year      = {2025},
  address   = {Varna, Bulgaria},
  publisher = {INCOMA Ltd., Shoumen, Bulgaria},
  url       = {https://aclanthology.org/2025.ranlp-1.49/},
  pages     = {403--412}
}

@inproceedings{warren2025show,
  title     = {Show Me the Work: Fact-Checkers' Requirements for Explainable Automated Fact-Checking},
  author    = {Warren, Greta and Shklovski, Irina and Augenstein, Isabelle},
  booktitle = {Proceedings of the 2025 CHI Conference on Human Factors in Computing Systems},
  pages     = {1--21},
  year      = {2025}
}

@misc{MBFC_edit_prc,
  author       = {MBFC},
  title        = {MBFC Editorial Process},
  url          = { https://mediabiasfactcheck.com/methodology/},
  note         = {Accessed 2026-05-04},
  year         = {2026},
  howpublished = {\url{https://mediabiasfactcheck.com/methodology/}}
}

@inproceedings{tan-etal-2021-reliability,
  title     = {Reliability Testing for Natural Language Processing Systems},
  author    = {Tan, Samson  and
      Joty, Shafiq  and
      Baxter, Kathy  and
      Taeihagh, Araz  and
      Bennett, Gregory A.  and
      Kan, Min-Yen},
  editor    = {Zong, Chengqing  and
      Xia, Fei  and
      Li, Wenjie  and
      Navigli, Roberto},
  booktitle = {Proceedings of the 59th Annual Meeting of the Association for Computational Linguistics and the 11th International Joint Conference on Natural Language Processing (Volume 1: Long Papers)},
  month     = aug,
  year      = {2021},
  address   = {Online},
  publisher = {Association for Computational Linguistics},
  url       = {https://aclanthology.org/2021.acl-long.321/},
  doi       = {10.18653/v1/2021.acl-long.321},
  pages     = {4153--4169}
}

@article{LIEW2021101721,
  title    = {Social cues and implications for designing expert and competent artificial agents: A systematic review},
  journal  = {Telematics and Informatics},
  volume   = {65},
  pages    = {101721},
  year     = {2021},
  issn     = {0736-5853},
  doi      = {https://doi.org/10.1016/j.tele.2021.101721},
  url      = {https://www.sciencedirect.com/science/article/pii/S073658532100160X},
  author   = {Tze Wei Liew and Su-Mae Tan}
}

@inproceedings{yang2025realfactbench,
  author    = {Shuo Yang and Yuqin Dai and Guoqing Wang and Xinran Zheng and Jinfeng Xu and Jinze Li and Zhenzhe Ying and Weiqiang Wang and Edith C. H. Ngai},
  title     = {RealFactBench: A Benchmark for Evaluating Large Language Models in Real-World Fact-Checking},
  booktitle = {Proceedings of the 33rd ACM International Conference on Multimedia (MM '25)},
  year      = {2025},
  publisher = {ACM},
  doi       = {10.1145/3746027.3758307},
  url       = {https://doi.org/10.1145/3746027.3758307}
}

@inproceedings{recasens2013linguistic,
  title     = {Linguistic models for analyzing and detecting biased language},
  author    = {Recasens, Marta and Danescu-Niculescu-Mizil, Cristian and Jurafsky, Dan},
  booktitle = {Proceedings of the 51st annual meeting of the Association for Computational Linguistics (volume 1: long papers)},
  pages     = {1650--1659},
  year      = {2013}
}

@article{andrew_guess_reshares_2023,
  title   = {Reshares on social media amplify political news but do not detectably affect beliefs or opinions},
  volume  = {381},
  number  = {6656},
  author  = {{Andrew Guess} and {Neil Malhotra} and {Jennifer Pan} and {Pablo Barberá} and {Hunt Allcott} and {Taylor Brown} and {Adriana Crespo-Tenorio} and {Drew Dimmery} and {Deen Freelon} and {Matthew Gentzkow} and {Sandra González-Bailón} and {Edward Kennedy} and {Young Mie Kim} and {David Lazer} and {Devra Moehler} and {Brendan Nyhan} and {Carlos Velasco Rivera} and {Jaime Settle} and {Daniel Robert Thomas} and {Emily Thorson} and {Rebekah Tromble} and {Arjun Wilkins} and {Magdalena Wojcieszak} and {Beixian Xiong} and {Chad Kiewiet de Jonge} and {Annie Franco} and {Winter Mason} and {Natalie Jomini Stroud} and {Joshua A. Tucker}},
  year    = {2023},
  journal = {Science}
}

@book{berinsky2023political,
  title     = {{Political Rumors: Why We Accept Misinformation and How to Fight It}},
  author    = {Berinsky, Adam J.},
  year      = {2023},
  publisher = {Princeton University Press},
  address   = {Princeton, NJ},
  isbn      = {9780691158389}
}

@article{sultan2024,
  author  = {Sultan, Mubashir and Tump, Alan N. and Ehmann, Nina and Lorenz-Speen, Philipp and Hertwig, Ralph and Gollwitzer, Anton and Kurvers, Ralf H.J.M},
  title   = {{Susceptibility to online misinformation: A systematic
meta-analysis of demographic and psychological factorsSusceptibility to online misinformation: A systematic
meta-analysis of demographic and psychological factors}},
  journal = {Advances in Experiment Social Psychology},
  year    = {2023},
  volume  = {67},
  pages   = {131-207}
}

@article{pennycook2021psychology,
  author  = {Pennycook, Gordon and Rand, David G.},
  title   = {{The Psychology of Fake News}},
  journal = {Trends in Cognitive Sciences},
  year    = {2021},
  volume  = {25},
  number  = {5},
  pages   = {388--402}
}

@article{costello2026large,
  title   = {{Large language models can effectively convince people to believe conspiracies}},
  author  = {Costello, Thomas H. and Pelrine, Kellin and Kowal, Matthew and Arechar, Antonio A. and Godbout, Jean-Fran{\c{c}}ois and Gleave, Adam and Rand, David and Pennycook, Gordon},
  journal = {arXiv preprint arXiv:2601.05050},
  year    = {2026},
  url     = {https://arxiv.org/abs/2601.05050},
  doi     = {10.48550/arXiv.2601.05050}
}

@inproceedings{DBLP:conf/iclr/ChenS24,
  author    = {Canyu Chen and
                  Kai Shu},
  title     = {{Can LLM-Generated Misinformation Be Detected?}},
  booktitle = {The Twelfth International Conference on Learning Representations, ICLR 2024, Vienna, Austria, May 7-11, 2024},
  publisher = {OpenReview.net},
  year      = {2024},
  url       = {https://openreview.net/forum?id=ccxD4mtkTU}
}

@article{jaidka2025misinformation,
  author     = {Jaidka, Kokil and Chen, Tsuhan and Chesterman, Simon and Hsu, Wynne and Kan, Min-Yen and Kankanhalli, Mohan and Lee, Mong Li and Seres, Gyula and Sim, Terence and Taeihagh, Araz and others},
  title      = {{Misinformation, Disinformation, and Generative AI: Implications for Perception and Policy}},
  journal    = {Digital Government: Research and Practice},
  year       = {2025},
  volume     = {6},
  number     = {1},
  pages      = {1--15},
  doi        = {10.1145/3689372},
  issue_date = {March 2025},
  publisher  = {Association for Computing Machinery},
  address    = {New York, NY, USA},
  url        = {https://doi.org/10.1145/3689372}
}

@article{andrew_guess_how_2023,
  title   = {How do social media feed algorithms affect attitudes and behavior in an election campaign?},
  volume  = {381},
  number  = {6656},
  author  = {{Andrew Guess} and {Neil Malhotra} and {Jennifer Pan} and {Pablo Barberá} and {Hunt Allcott} and {Taylor Brown} and {Adriana Crespo-Tenorio} and {Drew Dimmery} and {Deen Freelon} and {Matthew Gentzkow} and {Sandra González-Bailón} and {Edward Kennedy} and {Young Mie Kim} and {David Lazer} and {Devra Moehler} and {Brendan Nyhan} and {Carlos Velasco Rivera} and {Jaime Settle} and {Daniel Robert Thomas} and {Emily Thorson} and {Rebekah Tromble} and {Arjun Wilkins} and {Magdalena Wojcieszak} and {Beixian Xiong} and {Chad Kiewiet de Jonge} and {Annie Franco} and {Winter Mason} and {Natalie Jomini Stroud} and {Joshua A. Tucker}},
  year    = {2023},
  journal = {Science}
}

@article{danah_boyd_social_2010,
  title   = {Social Network Sites as Networked Publics: Affordances, Dynamics, and Implications.},
  author  = {{danah boyd}},
  year    = {2010},
  journal = {Networked Self: Identity, Community, and Culture on Social Network Sites (ed. Zizi Papacharissi)}
}

@book{benkler_wealth_2007,
  title     = {The Wealth of Networks: How Social Production Transforms Markets and Freedom},
  publisher = {Yale University Press},
  author    = {Benkler, Yochai},
  year      = {2007}
}

@misc{qwen3_1_7b,
  title        = {{Qwen3-1.7B}},
  author       = {{Qwen Team}},
  year         = {2025},
  howpublished = {\url{https://huggingface.co/Qwen/Qwen3-1.7B}},
  note         = {Hugging Face model card}
}

@inproceedings{kazuyoshi_ootani_external_2018,
  title     = {External Content-dependent Features for Web Credibility Evaluation},
  booktitle = {{IEEE} International Conference on Big Data},
  author    = {{Kazuyoshi Ootani} and {Hayato Yamana}},
  year      = {2018}
}

@inproceedings{fan_yang_xfake_2019,
  title     = {{XFake}: Explainable Fake News Detector with Visualizations},
  booktitle = {Proceedings of the 2019 World Wide Web Conference ({WWW} ’19)},
  author    = {{Fan Yang} and {Shiva K. Pentyala} and {Sina Mohseni} and {Mengnan Du} and {Hao Yuan} and {Rhema Linder} and {Eric D. Ragan} and {Shuiwang Ji} and {Xia (Ben) Hu}},
  year      = {2019}
}

@article{daron_acemoglu_model_2022,
  title   = {A Model of Online Misinformation},
  author  = {{Daron Acemoglu} and {Asuman Ozdaglar} and {James Siderius}},
  year    = {2022},
  journal = {National Bureau of Economic Research (U.S.)}
}

@article{katherine_ognyanova_network_2021,
  title   = {Network Approaches to Misinformation Evaluation and Correction},
  author  = {{Katherine Ognyanova}},
  year    = {2021},
  journal = {in Book: Networks, Knowledge Brokers, and the Public Policymaking {ProcessPublisher}: Palgrave Macmillan}
}

@article{srba2026survey,
  title     = {A survey on automatic credibility assessment using textual credibility signals in the era of large language models},
  author    = {Srba, Ivan and Razuvayevskaya, Olesya and Leite, Jo{\~a}o A and Moro, Robert and Schlicht, Ipek Baris and Tonelli, Sara and Garc{\'\i}a, Francisco Moreno and Lottmann, Santiago Barrio and Teyssou, Denis and Porcellini, Valentin and others},
  journal   = {ACM Transactions on Intelligent Systems and Technology},
  volume    = {17},
  number    = {2},
  pages     = {1--80},
  year      = {2026},
  publisher = {ACM New York, NY}
}

@techreport{graves2018understanding,
  title       = {Understanding the promise and limits of automated fact-checking},
  author      = {Graves, Lucas},
  year        = {2018},
  institution = {Reuters Institute for the Study of Journalism},
  type        = {Factsheet}
}

@misc{openai_gpt-5_2025,
  title        = {{GPT}-5 System Card},
  url          = {https://cdn.openai.com/gpt-5-system-card.pdf},
  author       = {{OpenAI}},
  year         = {2025},
  howpublished = {\url{https://cdn.openai.com/gpt-5-system-card.pdf}}
}

@article{zhang_search_2016,
  title   = {Search Engine Optimization: Comparison of Link Building and Social Sharing},
  volume  = {57},
  author  = {Zhang, Sonya and Cabage, Neal},
  year    = {2016},
  journal = {Journal of Computer Information Systems}
}

@article{williams_search_2023,
  title   = {Search engine manipulation to spread pro-Kremlin propaganda},
  author  = {Williams, Evan and Carley, Kathleen},
  year    = {2023},
  journal = {Harvard Kennedy School Misinformation Review}
}

@article{sehgal_mutual_2021,
  title   = {Mutual Hyperlinking Among Misinformation Peddlers},
  url     = {https://www.researchgate.net/publication/351095305_Mutual_Hyperlinking_Among_Misinformation_Peddlers},
  author  = {Sehgal, Vibhor and Peshin, Ankit and Afroz, Sadia and Farid, Hany},
  year    = {2021},
  journal = {{ArXiv} pre-print}
}

@article{sonia_castelo_topic-agnostic_2019,
  title   = {A Topic-Agnostic Approach for Identifying Fake News Pages},
  author  = {{Sonia Castelo} and {Thais Almeida} and {Anas Elghafari} and {Aécio Santos} and {Kien Phsm} and {Eduardo Nakamura} and {Juliana Freire}},
  year    = {2019},
  journal = {Companion Proceedings of the 2019 World Wide Web Conference ({WWW} ’19 Companion),}
}

@article{kondrup_credibench_2025,
  title    = {{CrediBench}: Building Web-Scale Network Datasets for Information Integrity},
  url      = {https://www.arxiv.org/pdf/2509.23340},
  author   = {Kondrup, Emma and Sabry, Sebastian and Abdallah, Hussein and Yang, Zachary and Zhou, James and Pelrine, Kellin and Godbout, Jean-Francois and Bronstein, Michael and Rabbany, Reihaneh and Huang, Shenyang},
  year     = {2025},
  journal  = {{ArXiv} pre-print}
}

@inproceedings{carragher_misinformation_2025,
  title     = {Misinformation Resilient Search Rankings with Webgraph-Based Interventions},
  volume    = {16},
  url       = {https://dl.acm.org/doi/full/10.1145/3670410},
  booktitle = {{ACM} Transactions on Intelligent Systems and Technology},
  author    = {Carragher, Peter and Williams, Evan and Carley, Kathleen},
  year      = {2025}
}

@article{yang_domaindemo_2025,
  title    = {{DomainDemo}: a dataset of domain-sharing activities among different demographic groups on Twitter},
  volume   = {12},
  doi      = {https://doi.org/10.1038/s41597-025-05604-6},
  author   = {Yang, Kai-Cheng and Goel, Pranav and Quintana-Mathé, Alexi and Horgan, Luke and {McCabe}, Stefan D. and Grinberg, Nir and Joseph, Kenneth and Lazer, David},
  year     = {2025},
  journal  = {Scientific Data}
}

@inproceedings{carragher_detection_nodate,
  title     = {Detection and Discovery of Misinformation Sources Using Attributed Webgraphs},
  doi       = {https://doi.org/10.1609/icwsm.v18i1.31309},
  booktitle = {Proceedings of the Eighteenth International {AAAI} Conference on Web and Social Media ({ICWSM}2024)},
  author    = {Carragher, Peter and Williams, Evan and Carley, Kathleen},
  year      = {2024}
}

@mastersthesis{aggarwal_assessment_2014,
  title  = {Assessment and Process Automation of Two Success Factors for Websites: Usability and Credibility},
  author = {Aggarwal, Sonal},
  year   = {2014},
  school = {International Institute of Information Technology, Hyderabad}
}

@inproceedings{ruchansky_csi_2017,
  title     = {{CSI}: A Hybrid Deep Model for Fake News Detection},
  url       = {https://arxiv.org/pdf/1703.06959},
  author    = {Ruchansky, Natali and Seo, Sungyong and Liu, Yan},
  year      = {2017},
  booktitle = {{CIKM} 2017 International Conference on Information and Knowledge Management}
}

@article{kaliyar_fakebert_2021,
  title    = {{FakeBERT}: Fake news detection in social media with a {BERT}-based deep learning approach},
  volume   = {80},
  url      = {https://link.springer.com/article/10.1007/s11042-020-10183-2?wt_mc=Internal.Event.1.SEM.ArticleAuthorOnlineFirst},
  author   = {Kaliyar, Rohit Kumar and Goswami, Anurag and Narang, Pratik},
  year     = {2021},
  journal  = {Multimedia Tools and Applications}
}

@inproceedings{gupta_tweetcred_2014,
  title     = {{TweetCred}: Real-Time Credibility Assessment of Content on Twitter},
  url       = {https://arxiv.org/abs/1405.5490},
  booktitle = {Proceedings of Social Informatics},
  author    = {Gupta, Aditi and Kumaraguru, Ponnurangam and Castillo, Carlos and Meier, Patrick},
  year      = {2014}
}

@inproceedings{xia_information_2012,
  title     = {Information Credibility on Twitter in Emergency Situation},
  url       = {https://xin-xia.github.io/publication/isi12.pdf},
  booktitle = {Pacific Asia Workshop on Intelligence and Security Informatics, {PAISI} 2012},
  author    = {Xia, Xin and Yang, Xiaohu and Wu, Chao and Li, Shanping and Bao, Linfeng},
  year      = {2012}
}

@inproceedings{castillo_information_2011,
  title     = {Information Credibility on Twitter},
  url       = {https://archives.iw3c2.org/www2011/proceedings/proceedings/p675.pdf#:~:text=On%20this%20paper%20we%20focus,of%20items%20on%20a%20recent},
  booktitle = {20th International World Wide Web Conference},
  author    = {Castillo, Carlos and Mendoza, Marcelo and Poblete, Barbara},
  year      = {2011}
}

@article{paka_cross-sean_2021,
  title    = {Cross-{SEAN}: A cross-stitch semi-supervised neural attention model for {COVID}-19 fake news detection},
  volume   = {107},
  url      = {https://www.sciencedirect.com/science/article/pii/S1568494621003161},
  author   = {Paka, William Scott and Bansal, Rachit and Kaushik, Abhay and Sengupta, Shubhashis and Chakraborty, Tanmoy},
  year     = {2021},
  journal  = {Applied Soft Computing}
}

@article{choudhary_linguistic_2021,
  title   = {Linguistic feature based learning model for fake news detection and classification},
  volume  = {169},
  url     = {https://www.sciencedirect.com/science/article/pii/S095741742030909X?via%3Dihub},
  doi     = {https://doi.org/10.1016/j.eswa.2020.114171},
  author  = {Choudhary, Anshik and Arora, Anuja},
  year    = {2021},
  journal = {Expert Systems with Applications}
}

@article{kumari_amfb_2021,
  title    = {{AMFB}: Attention based multimodal Factorized Bilinear Pooling for multimodal Fake News Detection},
  volume   = {184},
  url      = {https://www.sciencedirect.com/science/article/pii/S0957417421008320},
  author   = {Kumari, Rina and Ekbal, Asif},
  year     = {2021},
  journal  = {Expert Systems with Applications}
}

@inproceedings{min_factscore_2023,
  title     = {{FActScore}: Fine-grained Atomic Evaluation of Factual Precision in Long Form Text Generation},
  url       = {https://arxiv.org/pdf/2305.14251},
  booktitle = {In Proceedings of The 2023 Conference on Empirical Methods in Natural Language Processing},
  author    = {Min, Sewon and Krishna, Kalpesh and Lyu, Xinxi and Lewis, Mike and Yih, Wen-tau and Wei Koh, Pang and Iyyer, Mohit and Zettlemoyer, Luke and Hajishirzi, Hannaeh},
  year      = {2023}
}

@article{braun_defame_2024,
  title    = {{DEFAME}: Dynamic Evidence-based {FAct}-checking with Multimodal Experts},
  url      = {https://arxiv.org/html/2412.10510v1},
  journal  = {arXiv preprint arXiv:2412.10510},
  author   = {Braun, Tobias and Rothermel, Mark and Rohrbach, Marcus and Rohrbach, Anna},
  year     = {2024}
}

@misc{tian_web_2024,
  title        = {Web Retrieval Agents for Evidence-Based Misinformation Detection},
  url          = {https://arxiv.org/abs/2409.00009},
  author       = {Tian, Jacob-Junqi and Yu, Hao and Orlovskiy, Yury and Vergho, Tyler and Rivera, Mauricio and Goel, Mayank and Yang, Zachary and Godbout, Jean-Francois and Rabbany, Reihaneh and Pelrine, Kellin},
  note         = {\_eprint: 2409.00009},
  year         = {2024},
  howpublished = {\url{https://arxiv.org/abs/2409.00009}}
}

@article{curtis_veracity_2025,
  title  = {Veracity: An Open-Source {AI} Fact-Checking System},
  url    = {https://www.arxiv.org/abs/2506.15794},
  journal = {arXiv preprint arXiv:2506.15794},
  author = {Curtis, Taylor Lynn and Tuzel, Maximilian and William, Garneau and Gruaz, Manon and Pinder, Mike and Wang, Li Wei and Krishna, Sukanya and Godbout, Jean-Francois and Rabbany, Reihaneh and Pelrine, Kellin},
  year   = {2025}
}

@article{brin_anatomy_1998,
  title    = {The Anatomy of a Large-Scale Hypertextual Web Search Engine},
  volume   = {30},
  url      = {https://snap.stanford.edu/class/cs224w-readings/Brin98Anatomy.pdf},
  pages    = {107--117},
  author   = {Brin, Sergey and Page, Lawrence},
  year     = {1998},
  journal  = {Computer Networks}
}

@inproceedings{bian_rumor_2020,
  title     = {Rumor Detection on Social Media with Bi-Directional Graph Convolutional Networks},
  url       = {https://ojs.aaai.org/index.php/AAAI/article/view/5393},
  doi       = {https://doi.org/10.1609/aaai.v34i01.5393},
  booktitle = {The Thirty-Fourth {AAAI} Conference on Artificial Intelligence ({AAAI}-20)},
  author    = {Bian, Tian and Xiao, Xi and Xu, Tingyang and Zhao, Peilin and Huang, Wenbing and Rong, Yu and Huang, Junzhou},
  year      = {2020}
}

@misc{wang_liar_2017,
  title        = {"Liar, Liar Pants on Fire": A New Benchmark Dataset for Fake News Detection},
  url          = {https://arxiv.org/abs/1705.00648},
  author       = {Wang, William Yang},
  note         = {\_eprint: 1705.00648},
  year         = {2017},
  howpublished = {\url{https://arxiv.org/abs/1705.00648}}
}

@article{lin_high_2023,
  title    = {High level of correspondence across different news domain quality rating sets},
  volume   = {2},
  issn     = {2752-6542},
  url      = {https://doi.org/10.1093/pnasnexus/pgad286},
  doi      = {10.1093/pnasnexus/pgad286},
  pages    = {pgad286},
  number   = {9},
  author   = {Lin, Hause and Lasser, Jana and Lewandowsky, Stephan and Cole, Rocky and Gully, Andrew and Rand, David G and Pennycook, Gordon},
  note     = {\_eprint: https://academic.oup.com/pnasnexus/article-pdf/2/9/pgad286/51826595/pgad286.pdf},
  year     = {2023},
  month    = sep,
  journal  = {{PNAS} Nexus}
}

@inproceedings{nezafat_fake_2024,
  title     = {Fake News Detection with Retrieval Augmented Generative Artificial Intelligence},
  url       = {https://ieeexplore.ieee.org/document/10852474/authors#authors},
  doi       = {10.1109/FLLM63129.2024.10852474},
  author    = {Nezafat, Mohammad Vatani and Samet, Saeed},
  year      = {2024},
  booktitle = {2024 2nd International Conference on Foundation and Large Language Models ({FLLM})}
}

@inproceedings{yue_evidence-driven_2024,
  title     = {Evidence-Driven Retrieval Augmented Response Generation for Online Misinformation},
  url       = {https://arxiv.org/pdf/2403.14952},
  author    = {Yue, Zhenrui and Zeng, Huimin and Lu, Yimeng and Shang, Lanyu and Zhang, Yang and Wang, Dong},
  year      = {2024},
  booktitle = {{NAACL} 2024}
}

@misc{zhang_fakedetector_2019,
  title        = {{FAKEDETECTOR}: Effective Fake News Detection with Deep Diffusive Neural Network},
  url          = {https://arxiv.org/abs/1805.08751},
  author       = {Zhang, Jiawei and Dong, Bowen and Yu, Philip S.},
  note         = {\_eprint: 1805.08751},
  year         = {2019},
  howpublished = {\url{https://arxiv.org/abs/1805.08751}}
}

@article{zhao_fake_2024,
  title        = {Fake news detection based on dual-channel graph convolutional attention network.},
  url          = {https://link.springer.com/article/10.1007/s11227-024-05953-w#citeas},
  doi          = {https://doi.org/10.1007/s11227-024-05953-w},
  shortjournal = {The Journal of Supercomputing},
  author       = {Zhao, Mengfan and Zhang, Yutao and Rao, Guozheng},
  year         = {2024},
  journal      = {The Journal of Supercomputing}
}

@inproceedings{singhal_evidence-backed_2024,
  title     = {Evidence-backed Fact Checking using {RAG} and Few-Shot In-Context Learning with {LLMs}},
  url       = {https://arxiv.org/pdf/2408.12060},
  author    = {Singhal, Ronit and Patwa, Pransh and Patwa, Parth and Chadha, Aman and Das, Amitava},
  year      = {2024},
  booktitle = {The Seventh {FEVER} Workshop at {EMNLP} 2024}
}

@inproceedings{deng_cram_2025,
  title     = {{CrAM}: Credibility-Aware Attention Modification in {LLMs} for Combating Misinformation in {RAG}},
  url       = {https://arxiv.org/pdf/2406.11497},
  booktitle = {Proceedings of The 39th Annual {AAAI} Conference on Artificial Intelligence},
  author    = {Deng, Boyi and Wang, Wenjie and Zhu, Fengbin and Wang, Qifan and Feng, Fuli},
  year      = {2025}
}

@inproceedings{hu_compare_2021,
  title     = {Compare to the Knowledge: Graph Neural Fake News Detection with External Knowledge},
  url       = {https://aclanthology.org/2021.acl-long.62/},
  doi       = {10.18653/v1/2021.acl-long.62},
  booktitle = {Proceedings of the 59th Annual Meeting of the Association for Computational Linguistics and the 11th International Joint Conference on Natural Language Processing (Volume 1: Long Papers)},
  publisher = {Association for Computational Linguistics},
  author    = {Hu, Linmei and Yang, Tianchi and Zhang, Luhao and Zhong, Wanjun and Tang, Duyu and Shi, Chuan and Duan, Nan and Zhou, Ming},
  year      = {2021}
}

@inproceedings{cui_deterrent_2020,
  title     = {{DETERRENT}: Knowledge Guided Graph Attention Network for Detecting Healthcare Misinformation},
  isbn      = {978-1-4503-7998-4},
  url       = {https://doi.org/10.1145/3394486.3403092},
  doi       = {10.1145/3394486.3403092},
  series    = {{KDD} '20},
  pages     = {492--502},
  booktitle = {Proceedings of the 26th {ACM} {SIGKDD} International Conference on Knowledge Discovery \& Data Mining},
  publisher = {Association for Computing Machinery},
  author    = {Cui, Limeng and Seo, Haeseung and Tabar, Maryam and Ma, Fenglong and Wang, Suhang and Lee, Dongwon},
  note      = {event-place: Virtual Event, {CA}, {USA}},
  year      = {2020},
  address   = {New York, {NY}, {USA}}
}

@article{kleinberg_authoritative_1999,
  title    = {Authoritative sources in a hyperlinked environment},
  volume   = {46},
  issn     = {0004-5411},
  url      = {https://doi.org/10.1145/324133.324140},
  doi      = {10.1145/324133.324140},
  pages    = {604--632},
  number   = {5},
  author   = {Kleinberg, Jon M.},
  note     = {Place: New York, {NY}, {USA}
Publisher: Association for Computing Machinery},
  journal  = {Journal of the ACM},
  year     = {1999}
}

@misc{noauthor_common_2010,
  title        = {Common Crawl Web Graphs},
  url          = {https://commoncrawl.org/web-graphs},
  publisher    = {Common Crawl},
  year         = {2010},
  howpublished = {\url{https://commoncrawl.org/web-graphs}},
  author       = {{Common Crawl}},
  key          = {Common Crawl}
}

@misc{thibault_guide_2025,
  title        = {A Guide to Misinformation Detection Data and Evaluation},
  url          = {https://arxiv.org/abs/2411.05060},
  author       = {Thibault, Camille and Tian, Jacob-Junqi and Peloquin-Skulski, Gabrielle and Curtis, Taylor Lynn and Zhou, James and Laflamme, Florence and Guan, Yuxiang and Rabbany, Reihaneh and Godbout, Jean-François and Pelrine, Kellin},
  note         = {\_eprint: 2411.05060},
  year         = {2025},
  howpublished = {\url{https://arxiv.org/abs/2411.05060}}
}

@article{tversky1974,
  author  = {Tversky, Amos and Kahneman, Daniel},
  title   = {{Judgment under Uncertainty: Heursitics and Biases}},
  journal = {Science},
  year    = {1974},
  volume  = {185},
  number  = {4157}
}

@article{kulveit2025gradual,
  author  = {Kulveit, Jan and Douglas, Raymond and Ammann, Nora and Turan, Deger and Krueger, David and Duvenaud, David},
  title   = {{Gradual Disempowerment: Systemic Existential Risks from Incremental AI Development}},
  year    = {2025},
  month   = jan,
  journal = {arXiv}
}

@article{summerfield2024ai,
  author       = {Summerfield, Christopher and Argyle, Lisa and Bakker, Michiel and Collins, Teddy and Durmus, Esin and Eloundou, Tyna and Gabriel, Iason and Ganguli, Deep and Hackenburg, Kobi and Hadfield, Gillian and Hewitt, Luke and Huang, Saffron and Landemore, Helene and Marchal, Nahema and Ovadya, Aviv and Procaccia, Ariel and Risse, Mathias and Schneier, Bruce and Seger, Elizabeth and Siddarth, Divya and Sætra, Henrik Skaug and Tessler, MH and Botvinick, Matthew},
  title        = {How will advanced AI systems impact democracy?},
  year         = {2024},
  month        = sep,
  journal      = {arXiv},
  eprint       = {2409.06729},
  primaryclass = {cs.CY},
  note         = {25 pages}
}

@misc{simon2025dontpanic,
  author = {Simon, Felix M. and Altay, Sacha},
  title  = {Don’t Panic (Yet): Assessing the Evidence and Discourse Around Generative AI and Elections},
  year   = {2025},
  month  = jul
}

@techreport{Dunn2023GenderPlatformGovernance,
  author      = {Suzie Dunn and Tracy Vaillancourt and Heather Brittain},
  title       = {{Supporting Safer Digital Spaces}},
  institution = {Centre for International Governance Innovation},
  type        = {Special Report},
  year        = {2023},
  month       = jun
}

@article{Costello2024AIConspiracy,
  author  = {Costello, Thomas H. and Pennycook, Gordon and Rand, David G.},
  title   = {{Durably reducing conspiracy beliefs through dialogues with AI}},
  journal = {Science},
  volume  = {385},
  number  = {6714},
  pages   = {eadq1814},
  year    = {2024},
  doi     = {10.1126/science.adq1814}
}

@article{Doshi2024SleeperBots,
  author  = {Doshi, Jaiv and Novacic, Ines and Fletcher, Curtis and Borges, Mats and Zhong, Elea and Marino, Mark C. and Gan, Jason and Mager, Sophia and Sprague, Dane and Xia, Melinda},
  title   = {{Sleeper Social Bots: A New Generation of AI Disinformation Bots Are Already a Political Threat}},
  journal = {arXiv preprint},
  volume  = {arXiv:2408.12603},
  year    = {2024},
  url     = {https://arxiv.org/abs/2408.12603}
}

@article{HackenburgInPressLevers,
  author  = {Hackenburg, K. and Tappin, B. M. and Hewitt, L. and Saunders, E. and Black, S. and Lin, H. and Fist, C. and Margetts, H. and Rand, David G. and Summerfield, C.},
  title   = {{The Levers of Political Persuasion with Conversational AI}},
  journal = {Science},
  year    = {in press}
}

@article{lin2025persuading,
  title   = {Persuading Voters Using Human-Artificial Intelligence Dialogues},
  author  = {Lin, H. and Czarnek, G. and Lewis, B. and White, J. P. and Berinsky, A. J. and Costello, T. and Pennycook, G. and Rand, D. G.},
  journal = {Nature},
  volume  = {648},
  number  = {8093},
  pages   = {394--401},
  year    = {2025},
  month   = dec,
  doi     = {10.1038/s41586-025-09771-9}
}

@article{Matz2024PersonalizedPersuasion,
  author  = {Matz, Sandra C. and Teeny, Jacob D. and Vaid, Siddharth S. and Peters, H. and Harari, Gabriella M. and Cerf, Moran},
  title   = {{The Potential of Generative AI for Personalized Persuasion at Scale}},
  journal = {Scientific Reports},
  volume  = {14},
  pages   = {4692},
  year    = {2024},
  doi     = {10.1038/s41598-024-53755-0}
}

@article{chrysidis2026synthetic,
  title   = {The Synthetic Media Shift: Tracking the Rise, Virality, and Detectability of AI-Generated Multimodal Misinformation},
  author  = {Chrysidis, Zacharias and Papadopoulos, Stefanos-Iordanis and Papadopoulos, Symeon},
  year    = {2026},
  journal = {arXiv preprint arXiv:2604.15372},
  doi     = {10.48550/arXiv.2604.15372},
  url     = {https://arxiv.org/abs/2604.15372}
}

@article{borenstein2025community,
  title   = {Can Community Notes Replace Professional Fact-Checkers?},
  author  = {Borenstein, Nadav and Warren, Greta and Elliott, Desmond and Augenstein, Isabelle},
  year    = {2025},
  journal = {arXiv preprint arXiv:2502.14132},
  doi     = {10.48550/arXiv.2502.14132},
  url     = {https://arxiv.org/abs/2502.14132}
}

@article{dhingra2022templama,
  title   = {Time-Aware Language Models as Temporal Knowledge Bases},
  author  = {Dhingra, Bhuwan and Cole, Jeremy R. and Eisenschlos, Julian Martin and Gillick, Daniel and Eisenstein, Jacob and Cohen, William W.},
  journal = {Transactions of the Association for Computational Linguistics},
  volume  = {10},
  pages   = {257--273},
  year    = {2022}
}

@inproceedings{vu2024freshllms,
  title     = {{FreshLLMs}: Refreshing Large Language Models with Search Engine Augmentation},
  author    = {Vu, Tu and Iyyer, Mohit and Wang, Xuezhi and Constant, Noah and Wei, Jerry and Wei, Jason and Tar, Chris and Sung, Yun-Hsuan and Zhou, Denny and Le, Quoc and Luong, Thang},
  booktitle = {Findings of the Association for Computational Linguistics: ACL 2024},
  year      = {2024},
  note      = {arXiv:2310.03214}
}

@article{cazzamatta2025truthgame,
  title     = {The truth game: Verification factors behind fact-checkers' selection decisions},
  author    = {Cazzamatta, Regina},
  journal   = {Journalism},
  year      = {2025},
  publisher = {SAGE Publications},
  doi       = {10.1177/14648849251371952}
}

@inproceedings{strong2025tsver,
  title     = {{TSVer}: A Benchmark for Fact Verification Against Time-Series Evidence},
  author    = {Strong, Marek and Vlachos, Andreas},
  booktitle = {Proceedings of the 2025 Conference on Empirical Methods in Natural Language Processing (EMNLP)},
  pages     = {29894--29914},
  year      = {2025},
  address   = {Suzhou, China},
  note      = {arXiv:2511.01101}
}

@article{asudeh2020cherry,
  title   = {On Detecting Cherry-Picked Trendlines},
  author  = {Asudeh, Abolfazl and Jagadish, H. V. and Wu, You and Yu, Cong},
  journal = {Proceedings of the VLDB Endowment},
  volume  = {13},
  number  = {6},
  pages   = {939--952},
  year    = {2020},
  doi     = {10.14778/3380750.3380762}
}

@article{huang2026deepfact,
  title   = {{DeepFact}: Co-Evolving Benchmarks and Agents for Deep Research Factuality},
  author  = {Huang, Yukun and Ribeiro, Leonardo F. R. and Hardalov, Momchil and Dhingra, Bhuwan and Dreyer, Markus and Saligrama, Venkatesh},
  journal = {arXiv preprint arXiv:2603.05912},
  year    = {2026}
}

@article{DBLP:journals/corr/abs-2006-11343,
  author     = {Gautam Kishore Shahi and
                  Durgesh Nandini},
  title      = {{FakeCovid - A Multilingual Cross-domain Fact Check News Dataset
                  for COVID-19}},
  journal    = {CoRR},
  volume     = {abs/2006.11343},
  year       = {2020},
  url        = {https://arxiv.org/abs/2006.11343},
  eprinttype = {arXiv},
  eprint     = {2006.11343},
  bibsource  = {dblp computer science bibliography, https://dblp.org}
}

@article{sadeghi2025moscow_ai_propaganda,
  author  = {Sadeghi, McKenzie and Blachez, Isis},
  title   = {{A Well-Funded Moscow-Based Global ``News'' Network Has Infected Western Artificial Intelligence Tools Worldwide with Russian Propaganda}},
  journal = {NewsGuard},
  year    = {2025},
  month   = mar,
  url     = {https://www.newsguardtech.com/special-reports/moscow-based-global-news-network-infected-western-artificial-intelligence-russian-propaganda/}
}

@misc{unesco2025crisis,
  title        = {{Deepfakes and the Crisis of Knowing}},
  author       = {{UNESCO}},
  year         = {2025},
  howpublished = {\url{https://www.unesco.org/en/articles/deepfakes-and-crisis-knowing}}
}

@article{DBLP:journals/corr/HorneA17,
  author     = {Benjamin D. Horne and
                  Sibel Adali},
  title      = {{This Just In: Fake News Packs a Lot in Title, Uses Simpler, Repetitive
                  Content in Text Body, More Similar to Satire than Real News}},
  journal    = {CoRR},
  volume     = {abs/1703.09398},
  year       = {2017},
  url        = {http://arxiv.org/abs/1703.09398},
  eprinttype = {arXiv},
  eprint     = {1703.09398},
  bibsource  = {dblp computer science bibliography, https://dblp.org}
}

@inproceedings{ashraf-etal-2024-defakts,
  title     = {{DeFaktS: A German Dataset for Fine-Grained Disinformation Detection through Social Media Framing}},
  author    = {Ashraf, Shaina and
              Bezzaoui, Isabel and
              Andone, Ionut and
              Markowetz, Alexander and
              Fegert, Jonas and
              Flek, Lucie},
  booktitle = {Proceedings of the 2024 Joint International Conference on Computational Linguistics, Language Resources and Evaluation (LREC-COLING 2024)},
  month     = may,
  year      = {2024},
  address   = {Torino, Italia},
  publisher = {ELRA and ICCL},
  url       = {https://aclanthology.org/2024.lrec-main.409/},
  pages     = {4580--4591}
}

@article{isot,
  author  = {Ahmed, Hadeer and Traore, Issa and Saad, Sherif},
  title   = {{Detecting opinion spams and fake news using text classification}},
  journal = {SECURITY AND PRIVACY},
  volume  = {1},
  number  = {1},
  pages   = {e9},
  doi     = {https://doi.org/10.1002/spy2.9},
  url     = {https://onlinelibrary.wiley.com/doi/abs/10.1002/spy2.9},
  eprint  = {https://onlinelibrary.wiley.com/doi/pdf/10.1002/spy2.9},
  year    = {2018}
}

@article{RUMORS,
  author     = {Tam, Nguyen Thanh and Weidlich, Matthias and Zheng, Bolong and Yin, Hongzhi and Hung, Nguyen Quoc Viet and Stantic, Bela},
  title      = {{From anomaly detection to rumour detection using data streams of social platforms}},
  year       = {2019},
  issue_date = {May 2019},
  publisher  = {VLDB Endowment},
  volume     = {12},
  number     = {9},
  issn       = {2150-8097},
  url        = {https://doi.org/10.14778/3329772.3329778},
  doi        = {10.14778/3329772.3329778},
  journal    = {Proc. VLDB Endow.},
  month      = may,
  pages      = {1016–1029},
  numpages   = {14}
}

@inproceedings{wan2024evidence,
  title     = {What Evidence Do Language Models Find Convincing?},
  author    = {Wan, Alexander and Wallace, Eric and Klein, Dan},
  booktitle = {Proceedings of the 62nd Annual Meeting of the Association for Computational Linguistics (Volume 1: Long Papers)},
  pages     = {7468--7484},
  year      = {2024},
  publisher = {Association for Computational Linguistics},
  address   = {Bangkok, Thailand},
  doi       = {10.18653/v1/2024.acl-long.403},
  url       = {https://aclanthology.org/2024.acl-long.403/}
}

@inproceedings{hong2024gullible,
  title     = {Why So Gullible? Enhancing the Robustness of Retrieval-Augmented Models against Counterfactual Noise},
  author    = {Hong, Giwon and Kim, Jeonghwan and Kang, Junmo and Myaeng, Sung-Hyon and Whang, Joyce Jiyoung},
  booktitle = {Findings of the Association for Computational Linguistics: NAACL 2024},
  pages     = {2474--2495},
  year      = {2024},
  publisher = {Association for Computational Linguistics},
  address   = {Mexico City, Mexico},
  doi       = {10.18653/v1/2024.findings-naacl.159},
  url       = {https://aclanthology.org/2024.findings-naacl.159/}
}

@article{yin2008truthfinder,
  title   = {Truth Discovery with Multiple Conflicting Information Providers on the Web},
  author  = {Yin, Xiaoxin and Han, Jiawei and Yu, Philip S.},
  journal = {IEEE Transactions on Knowledge and Data Engineering},
  volume  = {20},
  number  = {6},
  pages   = {796--808},
  year    = {2008},
  doi     = {10.1109/TKDE.2007.190745}
}

@inproceedings{hwang2025rarag,
  title     = {Retrieval-Augmented Generation with Estimation of Source Reliability},
  author    = {Hwang, Jeongyeon and Park, Junyoung and Park, Hyejin and Kim, Sangdon and Park, Jungseul and Ok, Jungseul},
  booktitle = {Proceedings of the 2025 Conference on Empirical Methods in Natural Language Processing},
  pages     = {34267--34291},
  year      = {2025},
  publisher = {Association for Computational Linguistics},
  address   = {Suzhou, China},
  url       = {https://aclanthology.org/2025.emnlp-main.1738/}
}

@misc{wtoe5news_pope_2016,
  author       = {{WTOE 5 News}},
  title        = {Pope {Francis} Shocks World, Endorses {Donald Trump} for President, Releases Statement},
  year         = {2016},
  howpublished = {WTOE 5 News (defunct). Archived at the Internet Archive, snapshot of 15 November 2016},
  url          = {https://web.archive.org/web/20161115024211/http://wtoe5news.com/us-election/pope-francis-shocks-world-endorses-donald-trump-for-president-releases-statement/},
  note         = {Accessed via the Wayback Machine}
}

@misc{silverman_2016_buzzfeed,
  author       = {Silverman, Craig},
  title        = {The True Story Behind the Biggest Fake News Hit of the Election},
  year         = {2016},
  month        = dec,
  howpublished = {BuzzFeed News},
  url          = {https://www.buzzfeednews.com/article/craigsilverman/the-strangest-fake-news-empire}
}

@misc{factcheck_2016_pope,
  author       = {Robertson, Lori},
  title        = {Did the {Pope} Endorse {Trump}?},
  year         = {2016},
  month        = oct,
  howpublished = {FactCheck.org},
  url          = {https://www.factcheck.org/2016/10/did-the-pope-endorse-trump/}
}

@misc{snopes_2016_pope,
  author       = {Evon, Dan},
  title        = {{Did Pope Francis Shock World by Endorsing {Donald Trump for President?}}},
  year         = {2016},
  month        = jul,
  howpublished = {Snopes},
  url          = {https://www.snopes.com/fact-check/pope-francis-donald-trump-endorsement/}
}

@article{del_vicario_echo_2016,
  title   = {{The spreading of misinformation online}},
  author  = {Del Vicario, Michela and Bessi, Alessandro and Zollo, Fabiana and Petroni, Fabio and Scala, Antonio and Caldarelli, Guido and Stanley, H. Eugene and Quattrociocchi, Walter},
  journal = {Proceedings of the National Academy of Sciences},
  volume  = {113},
  number  = {3},
  pages   = {554--559},
  year    = {2016},
  doi     = {10.1073/pnas.1517441113}
}

@article{shao_spread_2018,
  title   = {{The spread of low-credibility content by social bots}},
  author  = {Shao, Chengcheng and Ciampaglia, Giovanni Luca and Varol, Onur and Flammini, Alessandro and Menczer, Filippo},
  journal = {Nature Communications},
  volume  = {9},
  number  = {1},
  pages   = {4787},
  year    = {2018},
  doi     = {10.1038/s41467-018-06930-7}
}

@inproceedings{pacheco_uncovering_2021,
  title     = {{Uncovering Coordinated Networks on Social Media: Methods and Case Studies}},
  author    = {Pacheco, Diogo and Flammini, Alessandro and Menczer, Filippo},
  booktitle = {Proceedings of the International AAAI Conference on Web and Social Media (ICWSM)},
  volume    = {15},
  pages     = {455--466},
  year      = {2021},
  doi       = {10.1609/icwsm.v15i1.18075}
}

@article{langville_survey_2006,
  title   = {{A Survey of Eigenvector Methods for Web Information Retrieval}},
  author  = {Langville, Amy N. and Meyer, Carl D.},
  journal = {SIAM Review},
  volume  = {47},
  number  = {1},
  pages   = {135--161},
  year    = {2006},
  doi     = {10.1137/S0036144503424786}
}

@inproceedings{thorne_fever_2018,
  title     = {FEVER: a Large-scale Dataset for Fact Extraction and VERification},
  author    = {Thorne, James and Vlachos, Andreas and Christodoulopoulos, Christos and Mittal, Arpit},
  booktitle = {Proceedings of NAACL-HLT},
  pages     = {809--819},
  year      = {2018}
}

@inproceedings{nakov_overview_2021,
  title     = {{The CLEF-2021 CheckThat! Lab on Detecting Check-Worthy Claims, Previously Fact-Checked Claims, and Fake News}},
  author    = {Nakov, Preslav and Barrón-Cedeño, Alberto and Elsayed, Tamer and et al.},
  booktitle = {CLEF},
  year      = {2021}
}

@misc{politifact,
  title        = {{PolitiFact}},
  author       = {{Poynter Institute}},
  year         = {2007},
  howpublished = {\url{https://www.politifact.com/}},
  note         = {Accessed: 2026-05-05}
}

@inproceedings{gao-etal-2023-rarr,
  title     = {{RARR: Researching and Revising What Language Models Say, Using Language Models}},
  author    = {Gao, Luyu  and
      Dai, Zhuyun  and
      Pasupat, Panupong  and
      Chen, Anthony  and
      Chaganty, Arun Tejasvi  and
      Fan, Yicheng  and
      Zhao, Vincent  and
      Lao, Ni  and
      Lee, Hongrae  and
      Juan, Da-Cheng  and
      Guu, Kelvin},
  editor    = {Rogers, Anna  and
      Boyd-Graber, Jordan  and
      Okazaki, Naoaki},
  booktitle = {Proceedings of the 61st Annual Meeting of the Association for Computational Linguistics (Volume 1: Long Papers)},
  month     = jul,
  year      = {2023},
  address   = {Toronto, Canada},
  publisher = {Association for Computational Linguistics},
  url       = {https://aclanthology.org/2023.acl-long.910/},
  doi       = {10.18653/v1/2023.acl-long.910},
  pages     = {16477--16508}
}

@misc{wang2025openfactcheck,
  title         = {{OpenFactCheck: Building, Benchmarking Customized Fact-Checking Systems and Evaluating the Factuality of Claims and LLMs}},
  author        = {Yuxia Wang and Minghan Wang and Hasan Iqbal and Georgi Georgiev and Jiahui Geng and Preslav Nakov},
  year          = {2025},
  eprint        = {2405.05583},
  archiveprefix = {arXiv},
  primaryclass  = {cs.CL},
  url           = {https://arxiv.org/abs/2405.05583},
  howpublished  = {\url{https://arxiv.org/abs/2405.05583}}
}

@inproceedings{tchechmedjiev_claimskg_2019,
  title     = {{ClaimsKG: A Knowledge Graph of Fact-Checked Claims}},
  author    = {Tchechmedjiev, Andon and Fafalios, Pavlos and Boland, Katarina and Gasquet, Malo and Zloch, Matth{\"a}us and Zapilko, Benjamin and Dietze, Stefan and Todorov, Konstantin},
  booktitle = {The Semantic Web -- ISWC 2019},
  series    = {Lecture Notes in Computer Science},
  volume    = {11778},
  pages     = {309--324},
  year      = {2019},
  publisher = {Springer},
  doi       = {10.1007/978-3-030-30796-7_20}
}

@article{kommers2026computational,
  author  = {Kommers, C.},
  title   = {Computational hermeneutics: evaluating generative AI as a cultural technology},
  journal = {Frontiers in Artificial Intelligence},
  volume  = {9},
  pages   = {1753041},
  year    = {2026},
  doi     = {10.3389/frai.2026.1753041},
  url     = {https://pmc.ncbi.nlm.nih.gov/articles/PMC12979437/}
}

@misc{serper2026api,
  author       = {{Serper}},
  title        = {{Serper: Google Search API}},
  year         = {2026},
  howpublished = {\url{https://serper.dev/}},
  note         = {Accessed: 2026-05-06}
}

\newpage


\appendix

\section{Fact-Checking Benchmark Audit}
\label{app:data}

\subsection{Benchmarks}

We use the following datasets, as gathered and made available by Thibault et al. \cite{thibault_guide_2025}:

\begin{itemize}
    \item  \textbf{LIAR \cite{wang_liar_2017}} is a widely used benchmark set of short political claims, labeled with fine-grained truthfulness ratings from PolitiFact \cite{politifact}, designed for claim-level fact-checking.
    \item \textbf{FakeCovid \cite{DBLP:journals/corr/abs-2006-11343}} is a multilingual dataset of COVID-19-related claims and news, covering multiple languages and domains, aimed at studying misinformation within a global health context.
    \item \textbf{ISOT Fake News \cite{isot}} is a large-scale dataset of real and fake news articles collected from online sources, commonly used for document-level fake news detection. 
    \item \textbf{Benjamin Political News \cite{DBLP:journals/corr/HorneA17}} is a dataset of political news articles designed to study the linguistic features of fake news, biased or satirical and mainstream media. 
    \item \textbf{ClaimsKG \cite{tchechmedjiev_claimskg_2019}} is a knowledge graph dataset of fact-checked claims, as aggregated from fact-checking organizations. 
    \item \textbf{RUMORS \cite{RUMORS}} is a dataset of social media posts and associated discussion threads centered around political rumors, to study their propagation.
\end{itemize}

To enforce balanced data between labels (data sources offer them under `True' / `False' / `Unverified' labels), and to manage computational costs (some datasets, which can run up to 5 web search API queries per claim, have upwards of 70\,000 data points), we downsample each label to 1000 samples before splitting each datasets into train-validation-test splits (60-20-20). 


\subsection{Conflicting Evidences in Datasets} 
\label{app:conflict}

Table \ref{tab:conflict} shows the rates of queries with conflicting evidence across evaluated datasets. They form considerable portion (>10\%) of 4 of them.

\begin{table}[ht]
\caption{Rates of conflicting evidence.}
\centering
\small
\begin{tabular}{lc}
\toprule
Dataset & Queries with conflicting evidence \\
\midrule
RUMORS \cite{RUMORS} & 17.07\%  \\
LIAR \cite{wang_liar_2017} & 1.67\% \\
ISOT \cite{isot} & 1.67\% \\
ClaimsKG \cite{tchechmedjiev_claimskg_2019} & 19.67\% \\
FakeCovid \cite{DBLP:journals/corr/abs-2006-11343} & 13.48\% \\
Benjamin \cite{DBLP:journals/corr/HorneA17} & 10.29\% \\
\bottomrule
\end{tabular}
\label{tab:conflict}
\end{table}

\subsection{Human Annotation Study}
\label{app:annotation-study}

We performed a human annotation study with five expert annotators, validating the classification of 200 randomly sampled queries from LIAR and ClaimsKG (100 each). These datasets were selected from the three datasets with the highest reported ambiguity rates. DeFakts was excluded because it is German-language, whereas the annotators are anglophone.
The results show moderate human-LLM agreement on the dataset with highest ambiguity rates, and low inter-rater agreement among our expert annotators, which directly supports our position. Indeed, if five expert human annotators cannot reliably assign a single category to these claims, benchmarks that silently treat every claim as cleanly verifiable are overlooking a real source of evaluation noise.

\begin{table}[t]
\centering
\caption{Human annotation study results on the LIAR and ClaimsKG datasets.}
\label{tab:human_annotation}
\begin{tabular}{lcccc}
\toprule
\multirow{2}{*}{Dataset} & \multicolumn{2}{c}{Human--LLM Agreement} & \multicolumn{2}{c}{Inter-Annotator Agreement} \\
\cmidrule(lr){2-3} \cmidrule(lr){4-5}
& Percent Agreement & Cohen's $\kappa$ & Percent Agreement & Fleiss' $\kappa$ \\
\midrule
LIAR     & 0.74 & 0.50 & 0.45 & 0.18 \\
ClaimsKG & 0.42 & 0.11 & 0.39 & 0.12 \\
\bottomrule
\end{tabular}
\end{table}

\section{Contextual Augmentation Experiments}
\label{app:exps}

\subsection{Numerical Reliability Scores}

 We use third-party domain credibility scores as aggregated by Lin et al. \cite{lin_high_2023}, who document high levels of agreement between diverse scoring sources. This Domain Quality Ratings (DQR)~\cite{lin_high_2023} dataset is among the largest sets of domains labelled with expert-driven credibility scores, comprising 11,520 such annotated domains collected from six expert sources, including media organizations and independent professional fact-checkers. These sources apply different scoring schemes and evaluate domains across multiple dimensions (e.g., trust, reliability, bias, and transparency). 

 \subsection{Webgraphs}
 
 For structural signals, we implement a domain query hook on the CrediBench Webgraphs \cite{kondrup_credibench_2025}, specifically covering their three latest months (Feb. -- April. 2025). The CrediBench Suite is a collection of monthly snapshots sourced from Common Crawl \cite{noauthor_common_2010}, processed into billion-scale parsable graphs. We access the dataset on Huggingface at \url{https://huggingface.co/datasets/credi-net/CrediBench}.

\subsection{Webgraph Hook Implementation}
\label{app:hook}

We implement a neighbor sampler hook on the webgraph, to query a given domain's $k$-hop neighborhood across a given month range. We build graph shards (256 by default) to make parsing for single-domain queries more efficient. The shard construction takes approximately 5 hours on a 4-CPU, 32G set-up. 

\subsection{Fact-Checking Pipeline Implementation}
\label{app:pipeline}

We offer support our arguments with empirical evidence pertaining to the importance and benefit of different contextual signals in fact-checking pipelines. We mainly investigate existing benchmarks for the presence of different types of claims; and evaluate LLM-as-fact-checkers on these benchmarks, comparing performance under different retrieval conditions. We use the OpenFactCheck \cite{wang2025openfactcheck} implementation of the RARR \cite{gao-etal-2023-rarr} fact-checker as our base pipeline, and the GPT-5 Mini Model \cite{openai_gpt-5_2025} across experiments. As used in OpenFactCheck, the LLM is equipped with web search through the Serper API \cite{serper2026api}. The `additive components' are prompt segments we add after retrieval to provide more information to the model (e.g., a numerical score of the source providing the evidence; individual conditions are described throughout Section \ref{sec:advantage}).

We define four experimental conditions over the base pipeline: 

\textbf{1 Control Condition}, where the fact-checking pipeline is used as-is. In a default setting, the LLM has Web Search activated, and can retrieve up to 5 documents per round, and up to 3 rounds. These are associated with commonly used defaults (e.g., \cite{curtis_veracity_2025}). 
\begin{promptcode}
Claim: {claim}
Search query: {query}
Evidence: {evidence}
Return exactly one label:
agrees | disagrees | ambiguous | unverifiable
\end{promptcode}

\textbf{3 Source-Related Conditions,} where the LLM Fact-Checker is prompted to investigate the source, either: 
    \begin{enumerate}
        \item \textbf{Source Attribution Reasoning:} given the domain name, a helper LLM is prompted to reason about it as follows: 
        \begin{promptcode}
Return a source-attribution prompt fragment for the given domain.

Source attribution checklist for '{domain}':\n
    - Publisher/Context: who is behind this domain and what is the publication context?
    - Source Type: is this a primary source or a secondary source for this claim?
    - Conflict of Interest: any plausible stake or incentive that could bias framing?
    - Outlet Category: news, government, academic, advocacy, commercial, or social platform?
\end{promptcode}
\vspace{.1in}
        \item \textbf{Numerical Reliability:} for each domain that provided evidence, the LLM is provided with a numerical score representative of its reliability, sourced from Lin et al. \cite{lin_high_2023}'s aggregate set, as follows:
\begin{promptcode}
Source note: '{domain}' has a trust score of {reliability_score:.4f}
(scores span [0,1], higher is better).
\end{promptcode}
\vspace{.1in}
        \item \textbf{Structural Context:} the LLM is provided the domain names of $n$ neighbors across $k$ hops, as follows:
\begin{promptcode}
Source context for {domain}: {len(neighbors)} peers: 
top_peers={', '.join(neighbors)}. Treat as a weak prior.
\end{promptcode}
\vspace{.1in}
We evaluate this condition in 2 hyperparameter settings, to vary in breadth and depth: 
\begin{itemize}
    \item $k=1, n=5$, over the 3 latest months; and    \item $k=2, n=3$, over the 3 latest months.
\end{itemize}
    
    \end{enumerate}


\textbf{Benchmark Analysis.} To analyze benchmark queries for different traits, we use GPT-5 Mini as-Judge, with the following prompts:

\begin{enumerate}
    \item \textbf{Verifiability}
\begin{promptcode}
system = (
            "You are a careful claim-analysis judge. "
            "Output exactly one label from 
                {has_justifiable_answer, no_justifiable_answer, unclear}."
        )

user = (
            "Claim:\n"
            f"{claim}\n\n"
            "Question:\n"
            "Does this claim have at least one justifiable answer?\n\n"
            "Return only one label:\n"
            "- has_justifiable_answer\n"
            "- no_justifiable_answer\n"
            "- unclear"
        )
\end{promptcode}

    \item \textbf{Ambiguity:}
\begin{promptcode}
system = (
            "You are a careful claim-analysis judge. "
            "Output exactly one label from 
            {multiple_justifiable_answers, single_clear, unclear_or_none}."
        )

user = (
            "Claim:\n"
            f"{clean_claim}\n\n"
            "Question:\n"
            "Under a normal, non-contrived reading, does this claim have more than one substantively different, "
            "defensible answer? 
            Use 'multiple_justifiable_answers' only when multiple answers could reasonably be correct, "
            "not merely because wording is broad or some details are omitted. 
            If one answer is clearly best, use 'single_clear'.\n\n"
            "Return only one label:\n"
            "- multiple_justifiable_answers\n"
            "- single_clear\n"
            "- unclear_or_none"
        )
\end{promptcode}
    \item \textbf{Subjectivity (Opinion):}
\begin{promptcode}
system = (
            "You are a careful claim-analysis judge. "
            "Output exactly one label from {objective, opinion, unclear}."
        )

user = (
            "Claim:\n"
            f"{clean_claim}\n\n"
            "Question:\n"
            "Does this claim pertain to an objective fact, or a subjective opinion?\n\n"
            "Return only one label:\n"
            "- objective\n"
            "- opinion\n"
            "- unclear"
        )
\end{promptcode}
\end{enumerate}

\subsection{Fact-checking Results}
\label{app:results}

We validated our results on a second, open-source, model: Qwen3-1.7B. Table~\ref{tab:resultsqrarr} shows these results on the RARR implementation. 
We also reproduced our experiments on an additional fact-checking pipeline, FactTool, as implemented in OpenFactCheck~\cite{wang2025openfactcheck}. 
Results are coherent across these settings; we even observe higher improvements on some datasets with Qwen3-1.7B (up to 12.2\%) than on GPT-5-Mini. In both pipeline implementations, contextual enrichment generally improves performance, with augmentations leading to improvements of at least 2 percentage points on every dataset. 

\begin{table}[b]
\centering
\caption{Accuracy across fact-checking benchmarks comparing baseline RAG against different augmentations: Structural Information around retrieved evidence sources (Topology 1-Hop and 2-Hop, providing domain names of each source's neighbors across 3 months) and Source Attribution (prompt engineering for context reasoning or numerical source scores). Results are obtained with Qwen3-1.7B on the RARR pipeline. \textbf{First} and \emph{second} best performances per dataset are highlighted.}
\vskip .1in
\label{tab:resultsqrarr}
\resizebox{\textwidth}{!}{%
\begin{tabular}{lccccc}
\toprule
Dataset & RAG & + Topology (1-Hop) & + Topology (2-Hop) & + Reasoning & + Reliability Score \\
\midrule
Benjamin \cite{DBLP:journals/corr/HorneA17} 
& 0.31 {\scriptsize$\pm$0.08} 
& \emph{0.41 {\scriptsize$\pm$0.03}} 
& \textbf{0.42 {\scriptsize$\pm$0.07}} 
& 0.38 {\scriptsize$\pm$0.03} 
& 0.35 {\scriptsize$\pm$0.02} \\

ClaimsKG \cite{tchechmedjiev_claimskg_2019} 
& 0.26 {\scriptsize$\pm$0.04} 
& 0.29 {\scriptsize$\pm$0.01} 
& \textbf{0.36 {\scriptsize$\pm$0.17}} 
& 0.29 {\scriptsize$\pm$0.01} 
& \emph{0.30 {\scriptsize$\pm$0.01}} \\

FakeCovid \cite{DBLP:journals/corr/abs-2006-11343} 
& 0.32 {\scriptsize$\pm$0.02} 
& 0.35 {\scriptsize$\pm$0.04} 
& 0.33 {\scriptsize$\pm$0.03} 
& \textbf{0.44 {\scriptsize$\pm$0.03}} 
& \emph{0.44 {\scriptsize$\pm$0.01}} \\

ISOT \cite{isot} 
& 0.27 {\scriptsize$\pm$0.01} 
& \emph{0.30 {\scriptsize$\pm$0.01}} 
& 0.28 {\scriptsize$\pm$0.01} 
& 0.28 {\scriptsize$\pm$0.01} 
& \textbf{0.30 {\scriptsize$\pm$0.01}} \\

LIAR \cite{wang_liar_2017} 
& 0.29 {\scriptsize$\pm$0.01} 
& \emph{0.32 {\scriptsize$\pm$0.01}} 
& \textbf{0.33 {\scriptsize$\pm$0.01}} 
& 0.28 {\scriptsize$\pm$0.02} 
& 0.29 {\scriptsize$\pm$0.02} \\

RUMORS \cite{RUMORS} 
& 0.41 {\scriptsize$\pm$0.01} 
& \textbf{0.47 {\scriptsize$\pm$0.02}} 
& \emph{0.43 {\scriptsize$\pm$0.03}} 
& 0.36 {\scriptsize$\pm$0.01} 
& 0.34 {\scriptsize$\pm$0.02} \\
\bottomrule
\end{tabular}
}
\end{table}

\begin{table}[t]
\centering
\caption{Accuracy across fact-checking benchmarks comparing baseline RAG against different augmentations: Structural Information around retrieved evidence sources (Topology 1-Hop and 2-Hop, providing domain names of each source's neighbors across 3 months) and Source Attribution (prompt engineering for context reasoning or numerical source scores). Results are obtained with Qwen3-1.7B on the FactTool pipeline. \textbf{First} and \emph{second} best performances per dataset are highlighted.}
\vskip .1in
\label{tab:resultsqfacttool}
\resizebox{\textwidth}{!}{%
\begin{tabular}{lccccc}
\toprule
Dataset & RAG & + Topology (1-Hop) & + Topology (2-Hop) & + Reasoning & + Reliability Score \\
\midrule
Benjamin \cite{DBLP:journals/corr/HorneA17}
& 0.45 {\scriptsize$\pm$0.02}
& \textbf{0.50 {\scriptsize$\pm$0.03}}
& 0.45 {\scriptsize$\pm$0.03}
& \emph{0.49 {\scriptsize$\pm$0.01}}
& 0.48 {\scriptsize$\pm$0.01} \\

ClaimsKG \cite{tchechmedjiev_claimskg_2019}
& 0.41 {\scriptsize$\pm$0.01}
& 0.41 {\scriptsize$\pm$0.01}
& \textbf{0.43 {\scriptsize$\pm$0.02}}
& \emph{0.42 {\scriptsize$\pm$0.01}}
& 0.41 {\scriptsize$\pm$0.01} \\

FakeCovid \cite{DBLP:journals/corr/abs-2006-11343}
& 0.52 {\scriptsize$\pm$0.02}
& 0.53 {\scriptsize$\pm$0.02}
& 0.53 {\scriptsize$\pm$0.02}
& \emph{0.54 {\scriptsize$\pm$0.01}}
& \textbf{0.54 {\scriptsize$\pm$0.01}} \\

ISOT \cite{isot}
& 0.45 {\scriptsize$\pm$0.01}
& \emph{0.47 {\scriptsize$\pm$0.02}}
& 0.46 {\scriptsize$\pm$0.01}
& \textbf{0.49 {\scriptsize$\pm$0.01}}
& 0.46 {\scriptsize$\pm$0.02} \\

LIAR \cite{wang_liar_2017}
& 0.42 {\scriptsize$\pm$0.03}
& \emph{0.45 {\scriptsize$\pm$0.01}}
& \textbf{0.45 {\scriptsize$\pm$0.02}}
& \emph{0.45 {\scriptsize$\pm$0.01}}
& 0.43 {\scriptsize$\pm$0.01} \\

RUMORS \cite{RUMORS}
& 0.65 {\scriptsize$\pm$0.01}
& 0.66 {\scriptsize$\pm$0.01}
& \emph{0.67 {\scriptsize$\pm$0.01}}
& \textbf{0.68 {\scriptsize$\pm$0.02}}
& 0.67 {\scriptsize$\pm$0.02} \\
\bottomrule
\end{tabular}
}
\end{table}

\section{Case Study: The 2016 ``Pope Endorses Trump'' Story}
\label{app:casestudy-pope}

\begin{casestudybox}{Case Study: The 2016 ``Pope Endorses Trump'' Story.}
\emph{Claim from 2016}: Pope Francis endorsed Donald Trump for President of the United States. \\

\emph{Evidence from 2016}: an article titled ``Pope Francis Shocks World, Endorses Donald Trump for President, Releases Statement'' published on the website WTOE5News~\cite{wtoe5news_pope_2016}, claiming the endorsement had been released from the Vatican. The story, together with an article with identical headline republished on \emph{Ending the Fed} in September, accumulated close to one million Facebook engagements before the election~\cite{silverman_2016_buzzfeed}. \\

\emph{Concurrent contradicting evidence}: no corresponding statement appeared in Vatican communications.  No reputable news outlet reported the endorsement~\cite{snopes_2016_pope}. At a press conference on 2 October 2016, Pope Francis publicly maintained, ``I never say a word about electoral campaigns''~\cite{factcheck_2016_pope}. \\

\emph{Contextual signals}: The primary source would be the Vatican Press Office. All news outlets reporting its communications would be secondary sources. WTOE5 News' domain had been registered barely 2 weeks before the story~\cite{silverman_2016_buzzfeed}. WTOE 5 News's own ``About'' page identified the site as ``a fantasy news website,'' publishing ``satire or pure fantasy''~\cite{factcheck_2016_pope}
\\

\emph{Resolution}: Settling the conflict required two moves that require contextual signals. First, acknowledge that WTOE 5 News is not the primary source. The primary source, Vatican Press Office, provides no supporting evidence at all. Second, weighting WTOE5News, the only secondary source reporting the endorsement: a newly registered domain, self identifying as publishing "fantasy news", against established outlets that, depending on the time of evidence retrieval, were either silent on the claim or had explicitly refuted it, resolved the conflict in favor of refutation.
\end{casestudybox}

In this case, we have factual conflict, where WTOE5News and \emph{Ending on the Fed} both propose opposing claims to the Vatican Press Office. Mainstream outlets fact-check WTOE5News' claim as false. Verifying this claim using content alone cannot resolve the conflict in the set of evidence.

\section{Case Study: The Eight-Second Attention Span.}
\label{app:casestudy-attention}
\begin{casestudybox}{Case Study: The Eight-Second Attention Span.}
\emph{Claim (2015)}: the average human attention span dropped from 12 seconds in 2000 to 8 seconds by 2013, shorter than a goldfish's. Reported by Time and the New York Times within days, attributed to a Microsoft Canada study~\cite{attention_span_goldfish,egan2016attention}. \\

\emph{New Evidence (2017)}: BBC investigations traced the cited claim and found that the Microsoft report did not measure attention in seconds and did not mention goldfish; the figure originated from a firm called Statistic Brain whose underlying sources did not support the claim~\cite{bbc2017key}. \\

\emph{Demonstrated Failure Modes:} an information verification system querying the web in 2015 will likely retrieve the coverage from Time and the New York Times while the same system might retrieve the new evidence in 2017 (Axis 2). Treating the evidences with equal weights while ignoring their publication time might fail to weight the new 2017 evidence correctly (Axis 3). 

\end{casestudybox}

The case study above illustrates how emerging evidence can overturn prior verifications, a common phenomenon. Therefore, when designing holistic information verification systems, one must consider the temporal nature of the task for its source and evidences. This is not reflected in most current benchmarks



\end{document}